\documentclass[11pt]{article}

\usepackage[letterpaper,margin=1in]{geometry}
\usepackage{amsmath,amssymb}
\usepackage[T1]{fontenc}
\usepackage{newtxtext,newtxmath}
\usepackage{dsfont}

\usepackage{graphicx}
\graphicspath{{./}}
\usepackage{booktabs,multirow,array,tabularx}
\usepackage[font=small,labelfont=bf]{caption}
\usepackage{tcolorbox}
\tcbuselibrary{breakable}
\usepackage[colorlinks=true,linkcolor=blue!50!black,citecolor=blue!50!black,urlcolor=blue!50!black]{hyperref}
\usepackage{microtype}
\usepackage{enumitem}
\usepackage{float}
\usepackage[section]{placeins}
\usepackage{xcolor}
\renewenvironment{abstract}{\small\begin{center}\bfseries\abstractname\end{center}\par\noindent\ignorespaces}{\par}

\title{Multi-Task Post-Training of Small Language Models for Industrial Job-Person Matching: From SFT Cold-Start to Reinforcement Learning}
\author{Fuyuan Zhang\textsuperscript{1,*}, Xiaodong Zhong\textsuperscript{1}, Huabi Liang\textsuperscript{1}, Ping Lu\textsuperscript{1}, Guirong Xu\textsuperscript{1}\\
Hengyuan Cao\textsuperscript{1}, Hui Zhang\textsuperscript{1}, Haidong Wang\textsuperscript{1}, Xiaohua Luo\textsuperscript{1}\\[6pt]\textsuperscript{1}51job, Inc., Shanghai, China\thanks{Corresponding author: zhangfu5702493@163.com}}
\date{}

\begin{document}
\maketitle

\begin{abstract}
Job-person matching is a core component of recruitment platforms. Large language models (LLMs) judge semantics better, yet deploying them here is difficult: online pipelines bound latency and concurrency, API and self-hosted inference costs scale with volume, and long chain-of-thought (CoT) tightens both. We study two scenarios and a low-cost path: resume screening must return a verdict in one minute, replacing a per-call external API with a self-hosted model; ad-invitation ranking must consume all JD--resume pairs in about ten minutes, so any slowdown misses the window. They leave one feasible region: a single small model with no-CoT inference.

We build on Qwen3-4B and organize JD dimension extraction, dimension-level matching, and overall matching into a capability ladder, with independent samples and one distillation pipeline for two-stage training: an SFT cold start followed by GSPO-based reinforcement learning (RL). On stratified evaluation sets (4,388/3,587/4,093), SFT (E9) raises the exact-match rate of both structured tasks from 23.0/14.2 to 72.4/59.8, and RL4 further to 88.4/64.1; overall matching stays near 0.64. Dimension extraction exceeds Qwen3.7-Max and DeepSeek-V4-Pro, dimension-level matching trails them by 3.6--7.8 pp yet beats Qwen3.7-Plus and DeepSeek-V4-Flash, and overall matching trades wins and losses with all four. RL gains shrink with reward verifiability: largest on extraction; on noisy semantic judgment, SFT must come first, with RL as conditional refinement.

Online experiments yield two re-ranking rules: the LLM re-ranking increment concentrates in a pCVR band, where in-band weighting helps, with limited cross-band gain; after rollout by job family, HR positive feedback rises in soft-semantic families and falls in hard-skill families, canceling out globally. LLM intervention in re-ranking should thus be opened by band and job family, not at full volume.
\end{abstract}


\section{Introduction}

Job-person matching is a core technical component of recruitment platforms. Every day a platform generates large volumes of job descriptions (JDs) and candidate resumes; when an employer posts a requirement, the platform screens the candidate pool, reaches a matching verdict, and passes suitable candidates on to the invitation stage. Three families of methods have served this component. Keyword and rule matching uses inverted indexes and hard constraints for recall filtering: it is interpretable and cheap, but covers only standardized jobs whose skill stacks can be enumerated. Statistical and deep models encode jobs, resumes, and behavioral logs into features and rank them with deep matching networks [1, 2], two-tower representations [3], or click prediction [4], often enriched with external signals such as knowledge graphs; the price is a dependence on feature engineering and annotated data, and a new job family usually means another round of feature work. The third family calls an external LLM API: semantically strong, but every judgment happens outside the platform and is billed per call, so cost scales with volume and neither serving capacity nor response time stays under our control.

Deep text matching took this task some way. BERT-style encoders performed stably on standard jobs, but traits such as communication, service orientation, and resume stability are hard to pin down as fields, so the model's judgment stopped at surface similarity. The semantic ability of LLMs opened a way past this bottleneck. LinkedIn's LANTERN [5] showed at industrial scale that LLM job-person fit and explanation generation pay off online, raising application rate and qualified applications by 0.24\% and 0.28\% respectively. That work targets English and combines an encoder and a decoder through multi-layer distillation; it presupposes a strong teacher that can be queried repeatedly and a relatively generous inference budget. Our Chinese recruitment platform faces a different question: given limited compute and strict latency, can one small model carry the whole chain?

Our work comes from two online application scenarios on the same platform, resume screening and ad-invitation ranking. Their constraints differ, yet both point to the same feasible region.

\textbf{Cost and self-hosting.} In resume screening, once an employer posts a requirement, the platform judges the candidate pool in one pass and returns a verdict or a report within one minute. The original solution called an external LLM API on demand. It was capable, but cost grew with volume, and scale was capped by call quotas and by the reliability of a third-party interface. Moving this capability onto a self-hosted 4B model within a fixed compute budget became an explicit engineering goal.

\textbf{Latency and throughput.} In ad-invitation ranking, a trigger sends the whole candidate set through selection and ranking, and the window from trigger to invitation is roughly ten minutes. That makes it a near-line scenario: it sits outside the online synchronous path, yet one batch still holds a huge number of pairs, so the model has to work through every JD--resume combination inside that window on a fixed compute budget. Latency per request eats directly into the batch's processing headroom.

One long CoT response runs to thousands of tokens and takes one to two minutes at measured decoding speed. That cannot sustain the concurrency of ad-invitation ranking, and it breaks the one-minute limit of resume screening, so long CoT is ruled out, along with any multi-round rewriting. The feasible region falls on the small single-model side; we take a 4B-class model with no-CoT inference. Evaluation and training follow the same protocol: we compare only under no-CoT inference and never look at scores from other inference modes.

Inside this boundary, three questions remain open. Direct evidence that a 4B model can acquire domain matching ability is missing. Long CoT already degrades systematically on 3B-class models [6], and distilling a small model from a strong reasoner runs into a learnability gap [7], but those findings come from mathematics and general reasoning; whether they carry over to tasks dominated by semantic judgment and structured extraction is unclear. The three tasks differ in label granularity, output form, and learning difficulty, so joint training may hit gradient conflict [8], and data construction through RL has to be unified. The budget is tighter still: the common industrial scale is tens of thousands of samples, hundreds to a thousand optimization steps, and a few GPUs. At that scale, which factor is first-order and which is only a second-order perturbation has no quantitative answer yet.

We therefore take Qwen3-4B as the base and organize the three tasks into a capability ladder. Dimension extraction (jd\_extractor) pulls eight categories of hiring requirements out of the JD text. Dimension-level matching (jd\_cv\_match) gives a verdict and a reason for each dimension. Overall matching (job\_match) decides directly on the JD and resume text. All three read Chinese JD and resume text, but their training samples are drawn independently per task and never overlap: the JD--resume pairs used by dimension-level matching are not reused extraction samples, and their dimension inputs come from a fixed teacher-annotated version; overall matching pairs do not overlap with dimension-level matching either. Conclusions from dimension-level matching are also reusable across scenarios. Training has two stages. The first is an SFT cold start that completes a 2$\times$2 main ablation over CoT (with versus without) and label space (binary versus 3-class), plus a mixed configuration that assigns inference mode per task. The second runs GSPO on the cold-start model to compare four curriculum strategies. Fig. 1 shows the overall framework.

\begin{figure}[htb]
\centering
\includegraphics[width=\linewidth]{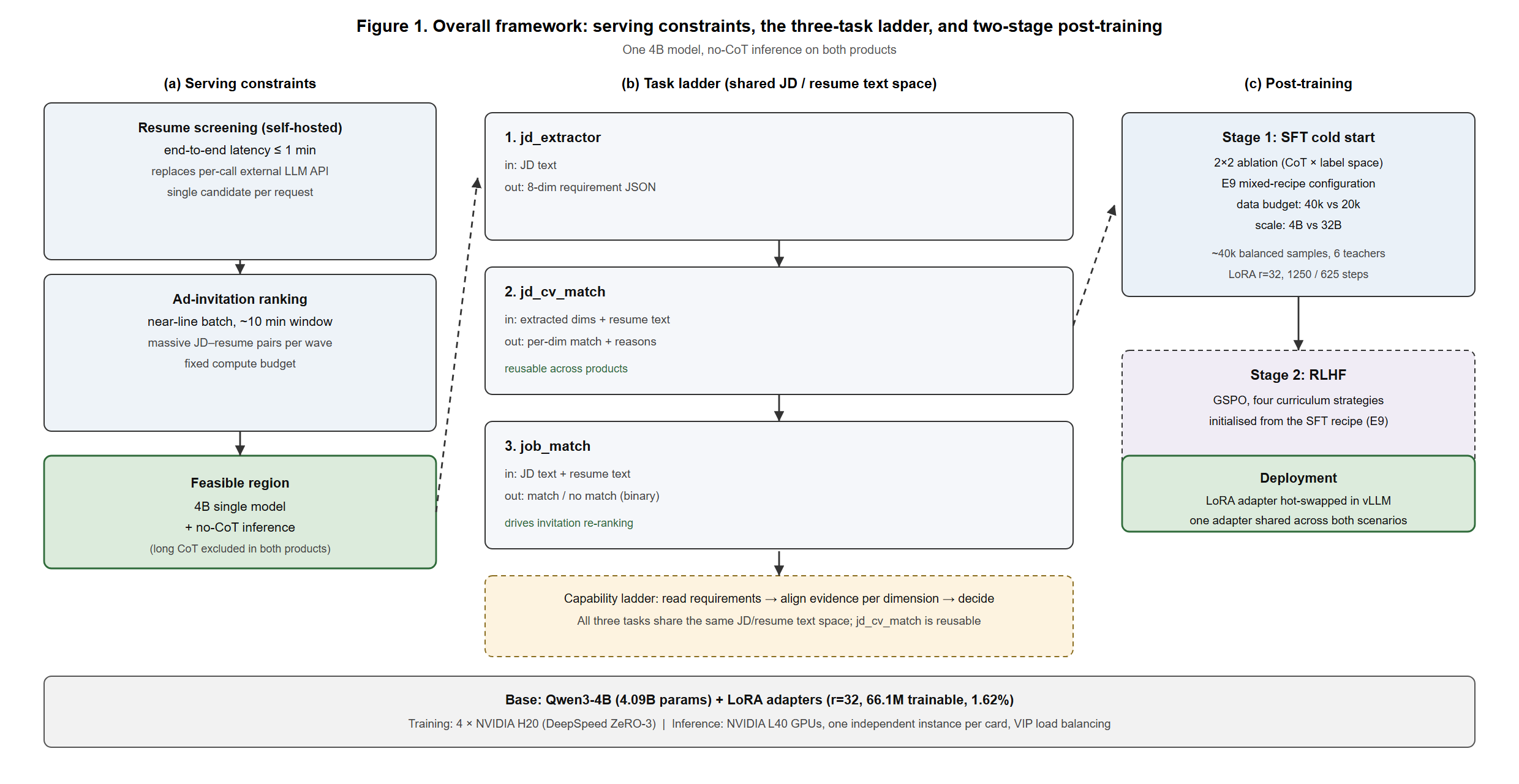}
\caption{Overall framework: two deployment scenarios, a three-task capability ladder, and two-stage post-training.}
\label{fig:1}
\end{figure}

The paper makes four contributions:

\begin{itemize}
  \item We give a single-model post-training pipeline covering three tasks and two scenarios, running from SFT cold start to GSPO-based RL, with no-CoT inference in both deployment and evaluation. Compared with the dual-model distillation of LANTERN, we keep one 4B base plus one hot-swappable LoRA adapter shared by three tasks and two scenarios, instead of maintaining several separate models.
  \item Under a small-data budget we rank the factors: label space and inference mode are first-order, while the marginal gain of CoT on overall matching is not statistically significant; the third class, possible match, brings little to a 4B model and dilutes the discrimination signal of the main classes.
  \item From a diagnosis of 38,254 online paired samples we derive a placement criterion for LLM intervention in re-ranking, namely that the increment holds only inside a specific pCVR band, and, through two months of A/B tests, a job-family boundary: soft-semantic jobs benefit and hard-skill jobs are hurt. The conclusion is not an aggregate lift number but where to use the signal and for whom.
  \item We complete a controlled comparison of four curriculum strategies on the same cold-start model, with identical sample multisets, hyperparameters, and epoch budget. Changing the source of the training distribution beats merely reordering samples, and the RL gain decreases with reward verifiability: +16.06 pp on extraction, +4.35 pp on dimension-level matching, and no change on overall matching.
\end{itemize}

These questions break into four testable sub-questions:

\begin{itemize}
  \item \textbf{RQ1}: Under a deployment boundary that enforces no-CoT, how should CoT and label space be chosen?
  \item \textbf{RQ2}: How do the training budget and model scale affect the three tasks?
  \item \textbf{RQ3}: Where should an LLM intervene in online re-ranking, and what is the job-family boundary of its applicability?
  \item \textbf{RQ4}: How should the four curriculum strategies of the RL stage be chosen?
\end{itemize}

\section{Related Work}

Five strands matter here: the modeling history of job-person fit, CoT on small models, multi-task reinforcement learning, curriculum learning, and data-constrained training with parameter-efficient fine-tuning.

\textbf{Job-person fit.} Deep methods typically map resumes and jobs into a shared representation space and match within it. Early work modeled resumes and jobs jointly from multi-source features [9]; later, the transferable deep global match network of BOSS Zhipin [1] moved matching ability from in-domain to out-of-domain, and a multi-view co-teaching network [2] handled false-negative noise in sparse interactions. LinkedIn's line of work moves from pretraining to distillation: TAROT [10] performs multi-task co-pretraining on semi-structured hierarchical data, and LANTERN [5] transfers a closed-source teacher into a classification model and an explanation model through multi-layer distillation. These works operate on the pretraining stage or on the distillation architecture. Unlike domain-adaptive pretraining [11], we leave pretraining untouched and use post-training to align one general 4B model with three Chinese recruitment tasks.

\textbf{Small models and CoT.} Evidence on whether CoT is learnable for small models is mostly negative. CoT prompting [12] elicits intermediate reasoning in large models, but distilling a small model from a strong reasoner runs into a learnability gap [7]. Luo et al. [6] call the phenomenon Long CoT Degradation: models at 3B and below degrade visibly on limited long-chain data, losing up to 75\% of their original performance when trained on 8k long-chain samples, and the degradation eases as model scale grows and recovers as data grows. The controlled experiments of Zhao et al. [13] suggest reading CoT as a structured inductive bias shaped by the training distribution, which fails once the input leaves that distribution. Most of these conclusions come from mathematics and general reasoning; we add evidence from semantic judgment in Chinese recruitment and separate the CoT effect on extraction and matching from that on mathematical reasoning.

\textbf{Multi-task reinforcement learning.} For small models, several algorithm-level simplifications are available. GRPO [14] removes the value network with group-relative advantages. DAPO [15] uses dynamic sampling to discard zero-variance samples whose rewards are identical within a group. GSPO [16] moves the importance ratio from the token level to the sequence level. In multi-task settings the harder problem is how rewards combine across tasks: CGPO [17] fuses feedback from several tasks into one scalar and observes that a unified linear reward is easily hijacked by a single task. We take GSPO's sequence-level ratio and clipping as the optimization objective and reuse zero-variance filtering for curriculum sampling. Unlike the fusion route of CGPO, we partition tasks by optimization step; each step's batch holds one task with its own reward function, so reward mixing and the task hijacking it causes never arise (see Sec. 4.5).

\textbf{Curriculum learning.} Mainstream multi-task curricula let sample difficulty or task weight change as training proceeds. DSCL [18] schedules the curriculum by per-subtask mastery, AdaRFT [19] keeps difficulty inside a challenging-but-solvable interval, and SEC [20] casts curriculum selection as a non-stationary multi-armed bandit; classical curriculum learning and its survey organize samples by increasing difficulty [21, 22]. One independent piece of evidence from multi-task optimization [23] finds no stable gain over standard training, which is consistent with our static curricula.

\textbf{Data-constrained training and parameter-efficient fine-tuning.} Under a scarce-data budget, repeating the same samples for a few epochs costs limited performance [24], which is why our static curricula reuse one dataset across epochs. Reinforcement learning with verifiable rewards (RLVR) raises pass@1 but can compress coverage at larger k in pass@k [25], so pass@1 alone does not describe the full effect of RL. All our models are fine-tuned with LoRA [26]; trainable parameters amount to 1.62\% of the 4B model. Three tasks and two scenarios currently share one adapter, which can be hot-swapped in a multi-adapter serving system [27], and can be split by scenario or request form later without touching the base.

\section{Task Definition and Problem Setup}

\subsection{The Three Tasks}

The three tasks read the same Chinese JD and resume text and answer progressively deeper questions: what the job requires, whether the candidate satisfies each requirement, and whether the pair matches overall. Their training samples, however, are drawn independently per task and never overlap. Table 1 lists input, output, and service position.

\begin{table}[H]
\centering
\caption{Definitions of the three tasks.}
\label{tab:1}
\small
\begin{tabularx}{\linewidth}{@{}>{\raggedright\arraybackslash}p{2.55cm} >{\raggedright\arraybackslash}X >{\raggedright\arraybackslash}X >{\raggedright\arraybackslash}X@{}}
\toprule
Task & Input & Output & Service position \\
\midrule
Dimension extraction (jd\_extractor) & JD text & Eight requirement dimensions, structured JSON & Step 1 of resume screening \\
Dimension-level matching (jd\_cv\_match) & Output of dimension extraction + resume text & Per-dimension verdict and reason & Step 2 of resume screening, reusable across scenarios \\
Overall matching (job\_match) & JD text + resume text & 3-class (match / possible match / no-match) or binary (match / no-match) & Re-ranking score in ad-invitation ranking \\
\bottomrule
\end{tabularx}
\par\smallskip{\footnotesize\raggedright\setlength{\parindent}{0pt} Note: The eight requirement dimensions are school type, major, language, enrollment type, identity, certificate, work experience, and skill. The 3-class and binary settings are two independent label spaces, used by different training groups (see Sec. 4.2).\par}
\end{table}

Dimension extraction carries three hard constraints, all meant to keep the output stable and directly parseable by downstream programs: extracted content must stay close to the source text with no unsupported rewriting; only hiring requirements are extracted, while duty content unrelated to requirements is ignored; and a dimension with no explicit requirement is omitted rather than emitted as an empty value.

Dimension-level matching takes the output of dimension extraction as input and judges each dimension, returning a verdict and a reason; in training and evaluation this input comes from a fixed teacher-annotated version. It answers whether the candidate satisfies each requirement in turn, and that judgment is not tied to the decision rules of any particular application. Its input is the normalized dimensions plus the resume rather than the JD text, so one set of conclusions serves several scenarios, which makes it the most reusable of the three tasks.

Overall matching reads the raw text and skips the first two steps. It has two label spaces during training: the 3-class setting keeps possible match as a buffer class for disputes, while the binary setting keeps only match and no-match. The two serve different training groups and form one comparison in Sec. 4.2.

\subsection{Service Constraints}

Table 2 lists deployment conditions for the two scenarios. Their pipeline form and batch size differ widely; what they share is that inference mode is fixed to no-CoT.

\begin{table}[H]
\centering
\caption{Deployment constraints of the two scenarios.}
\label{tab:2}
\small
\begin{tabularx}{\linewidth}{@{}>{\raggedright\arraybackslash}p{2.2cm} >{\raggedright\arraybackslash}X >{\raggedright\arraybackslash}X@{}}
\toprule
Dimension & Resume screening & Ad-invitation ranking \\
\midrule
Pipeline form & Online call, whole pipeline within 1 min & Near-line batch, about 10 min window \\
Work per request & Single candidate & All JD--resume pairs of one batch \\
Inference mode & No-CoT enforced & No-CoT enforced \\
Service goal & Replace a per-call external API with a self-hosted 4B deployment, lowering call cost & Consume the whole batch under a fixed compute budget \\
Base model & Qwen3-4B, one model plus a LoRA adapter & Same \\
\bottomrule
\end{tabularx}
\par\smallskip{\footnotesize\raggedright\setlength{\parindent}{0pt} Note: Latency is end-to-end and includes pre- and post-processing; the 10-minute re-ranking window runs from task trigger to invitation and excludes platform-side queuing and delivery-channel latency. Measured latency and throughput are in Sec. 5.6.\par}
\end{table}

The two scenarios differ by orders of magnitude in work per request, yet neither can afford to expand a single request into a long CoT: resume screening is bound by a one-minute total limit and ad-invitation ranking by per-batch throughput. The same boundary rules out self-reflective multi-round rewriting [28]; one forward pass has to return the answer. The deployed form and service metrics on the inference side are in Sec. 5.6.

\section{Method}

\subsection{Data Engineering}

Data engineering has to satisfy two requirements at once: keeping the training distribution close to online inference, and making labels trustworthy enough to serve directly as verifiable rewards. The first comes from temporal splitting and stratified sampling, the second from multi-teacher voting. Fig. 2 shows the construction pipeline.

\begin{figure}[htb]
\centering
\includegraphics[width=0.82\linewidth]{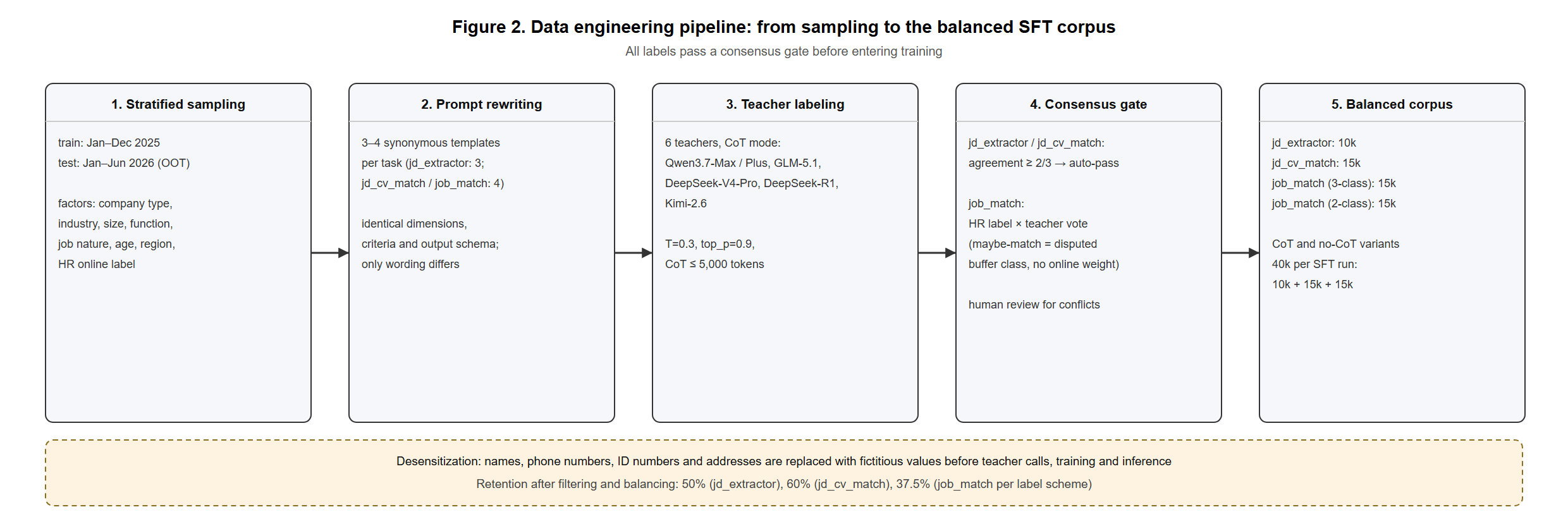}
\caption{Data construction pipeline: stratified sampling, prompt paraphrasing, multi-teacher annotation, voting with HR verification, and per-task balancing.}
\label{fig:2}
\end{figure}

\subsubsection{Stratified Sampling}

Training samples come from January to December 2025 and evaluation samples from January to June 2026, forming an out-of-time (OOT) set that rules out leakage in time. Stratification factors cover three sides: company type, industry, size, job family, job nature, and campus versus experienced hiring on the JD side; age band and regional distribution on the resume side; and the match category marked by online HR behavior on the label side. The evaluation set for overall matching is further restricted to samples that reach the conventional online re-ranking stage, so that the input distribution of offline evaluation matches the online intervention point.

The SFT main evaluation set holds 1,063 samples for all three tasks, sampled at the granularity of the lowest-level fine-grained job family: one sample per family, with no family drawn twice, so that the test set spreads as widely as possible across families. We did not enlarge the set because pass@k draws 256 samples per item, and a single evaluation over more than 4,000 items takes too long. For overall matching, another 4,093 samples are drawn by job family $\times$ difficulty for the classification metrics, of which 1,975 carry negative feedback and 2,118 carry HR positive feedback.

The 1,063 samples carry the final measurement of the SFT stage, but their size cannot resolve 1--3 pp differences between curricula. The RL stage therefore draws a separate expanded stratified set inside the same OOT window (4,388 for dimension extraction, 3,587 for dimension-level matching) as its final evaluation; overall matching reuses the 4,093 stratified samples without drawing anew. Stratification factors and the correctness rule stay unchanged, and only multiple samples per job family are allowed. The two pass@k sets share the time window, protocol, and correctness rule and differ only in size, so absolute values are not comparable across tables; comparisons within the SFT stage still rest on the 1,063 set.

SFT and RL share the same time window and the same stratification protocol. In the two-stage comparison the cold-start model is re-measured on the very samples used for RL, so results pair sample by sample and the two stages never rely on separate test sets.

\subsubsection{Multi-Teacher Distillation and Label Fusion}

Single-teacher labeling writes a teacher's own preferences into the training data; distilling from a single teacher is data-efficient [29], but we use multi-teacher voting to weaken this effect. Each task gets 3--4 paraphrased prompts (3 for dimension extraction, 4 each for dimension-level matching and overall matching) [30], so that the model does not overfit one template. Six teacher models (Qwen3.7-Max, Qwen3.7-Plus, GLM-5.1, DeepSeek-V4-Pro, DeepSeek-R1, Kimi-2.6; versions and call windows in Appendix C) all label in CoT mode with one sample per teacher, temperature = 0.3, top\_p = 0.9, and a 5,000-token CoT cap. Every teacher is called through a cloud vendor API, and the text sent to the API has been de-identified as described in Sec. 4.1.4.

CoT enters in exactly two places: label creation and SFT data construction. The student's SFT data exist in a CoT and a CoT-free version; RL rollouts and all evaluation use no-CoT output. Teachers also produce a single no-CoT output when they serve as baselines, so that comparison carries no inference-mode difference. The distillation pipeline is not bound to teacher versions; teachers can be replaced wholesale as the APIs iterate.

Fusion rules differ by task. Extraction and dimension-level matching pass automatically at teacher agreement $\ge$2/3, and samples below 2/3 go to manual review; counted over all training samples (SFT and RL combined), reviewed samples take 8.3\% and 15.1\% respectively, without a per-stage breakdown.

Overall matching takes the online HR verdict as the primary label and demands a consistent conclusion among the six teachers with no more than half in the opposite direction. If HR says match, at least one teacher says match, and no more than half say no-match, the sample is labeled match; if HR says no-match, at least one teacher says no-match, and no more than half say match, it is labeled no-match. The 3-class version adds possible match: HR says match while teachers coexist only on no-match + possible match (more than one supporter on each side), or HR says no-match while teachers coexist only on match + possible match (same condition).

Coverage of both rules exceeds 80\%. Uncovered samples are dropped outright; they fall into two groups: most teachers point opposite to HR, or the sample falls outside the scorable range. Online HR labels are noisy to begin with, and multi-teacher voting doubles here as label cleaning.

Possible match is not a production label. Online ground truth contains only match and no-match; the sole role of this class is to absorb the disputed and uncertain cases that would otherwise disturb a decision, keeping the boundary between the two main classes cleaner, and these samples take part in no online weight assignment.

\subsubsection{Data Scale and Mix}

Table 3 gives the scale of the three data lines in the SFT cold-start stage; curriculum data for the RL stage is excluded here (see Sec. 4.5). Raw distillation for the three lines runs about 1.7--2.7 times the volume that enters training; after consistency filtering and class balancing by fine-grained job family, retention falls between 37.5\% and 60\%.

\begin{table}[H]
\centering
\caption{SFT cold-start training data: scale and class mix.}
\label{tab:3}
\small
\begin{tabularx}{\linewidth}{@{}>{\raggedright\arraybackslash}p{3.4cm} c c c >{\raggedright\arraybackslash}X@{}}
\toprule
Task & Raw distilled & Training samples & Retention & Class ratio \\
\midrule
Dimension extraction & 20k & 10k & 50\% & --- \\
Dimension-level matching & 25k & 15k & 60\% & --- \\
Overall matching (3-class) & 40k & 15k & 37.5\% & match : no-match : possible match = 4 : 4 : 2 \\
Overall matching (binary) & 40k & 15k & 37.5\% & match : no-match = 5 : 5 \\
\bottomrule
\end{tabularx}
\par\smallskip{\footnotesize\raggedright\setlength{\parindent}{0pt} Note: Training counts are the volume inside one training group, where the three tasks together give 40k samples per group. The two overall-matching rows come from the same raw space of January to December 2025, independently distilled at 40k under the 3-class and the binary protocol and then filtered and balanced to 15k each. The 4:4 match and no-match samples shared by the two groups consist of identical JD--resume pairs, and their prompts differ only slightly with the label space; the 3-class group adds 2 portions of possible match as confusable samples, while the binary group has no such class and fills its extra 1:1 in the 5:5 with clearer match and no-match samples. The two groups share the raw space and the training configuration, and differ in label space and in how these 2 portions are composed. Retention is training samples divided by raw distilled volume, where raw refers to the volume before filtering and balancing.\par}
\end{table}

As the note to Table 3 states, the two groups share the 4:4 match and no-match samples while the extra 2 portions differ with the label space. Training steps and hyperparameters are identical, so the groups remain comparable, but the sources of difference include the label space and the composition of those 2 portions (see Sec. 4.2). This is not a design oversight but a direct consequence of the label space: keeping possible match necessarily requires confusable samples, and the binary setting has no such class and can only fill the gap with clearer ones. The comparison therefore measures the overall trade-off between the two schemes, not a single-factor effect of changing the number of classes.

\subsubsection{Data Compliance and De-identification}

One set of rules governs three points in data handling: fields used as model input, text sent to teachers, and retention of online statistics. Name, mobile number, identity ID, address and similar fields never serve as model input; they carry no information relevant to the three tasks, and removing them affects neither training nor evaluation. JD and resume text pass through a de-identification module before multi-teacher distillation, which replaces typical names, mobile numbers, and identity IDs with fictitious values; local training and inference use the same de-identified data and never touch the originals. The online A/B test aggregates metrics only and writes no individual text to disk.

This process covers every outbound channel. All six teachers are called through cloud APIs and only de-identified text is sent, so candidate identity information never reaches a third-party service; test labels come from online HR behavior and have no overlap with teacher calls.

\subsection{SFT Cold-Start Design}

Cold start has to answer two questions at once: whether overall matching uses a 3-class or a binary label space, and whether training data carries CoT. Each factor takes two levels, forming a 2$\times$2 main ablation; one mixed configuration that assigns inference mode per task is added as the recommended setting and the starting point for RL. Table 4 lists the nine configurations.

\begin{table}[H]
\centering
\caption{Nine SFT cold-start configurations.}
\label{tab:4}
\small
\begin{tabularx}{\linewidth}{@{}>{\raggedright\arraybackslash}p{1.2cm} >{\raggedright\arraybackslash}p{1.7cm} >{\raggedright\arraybackslash}p{6.0cm} >{\raggedright\arraybackslash}p{1.2cm} >{\raggedright\arraybackslash}p{1.1cm} >{\raggedright\arraybackslash}X@{}}
\toprule
Group & job\_match label space & Training data & Samples & Steps & Role \\
\midrule
E1 & 3-class & with CoT & 40k & 1250 & main ablation \\
E2 & 3-class & without CoT & 40k & 1250 & main ablation \\
E3 & binary & with CoT & 40k & 1250 & main ablation \\
E4 & binary & without CoT & 40k & 1250 & main ablation / pure no-CoT baseline \\
E9 & binary & overall matching with CoT, extraction and dimension-level matching without CoT & 40k & 1250 & recommended / RL starting point \\
E5--E8 & as E1--E4 in order & as E1--E4 in order & 20k & 625 & halved-budget control \\
\bottomrule
\end{tabularx}
\end{table}

E1--E4 and E9 share one base and one step budget; they differ in the class space of overall matching, in inference mode, and in how the extra 2 portions are drawn under the 3-class and binary settings. Against E4, E9 keeps the extraction and dimension-level matching data identical and swaps only overall matching to the CoT version; measured fluctuation between the two on extraction and dimension-level matching falls inside the noise band ($\pm$1.5 pp), so what is really tested is the training configuration of overall matching itself.

The two factors answer different questions. Label space asks whether a disputed sample deserves its own class: the 3-class setting keeps possible match as a buffer, while the binary setting forces a choice between match and no-match. Inference mode asks in what form the teacher's knowledge should be handed to the student: with CoT the intermediate reasoning goes along, without CoT only the final verdict. Whether a 4B model can digest CoT, and whether the disputed class dilutes the main-class signal, are questions for Sec. 5.2.

Training hyperparameters are in Table 5.

\begin{table}[htbp]
\centering
\caption{Training hyperparameters for the 4B model.}
\label{tab:5}
\footnotesize
\begin{tabularx}{\linewidth}{@{}>{\raggedright\arraybackslash}p{3.3cm} >{\raggedright\arraybackslash}X@{}}
\toprule
Item & Value \\
\midrule
Base & Qwen3-4B (4,088,528,384 total parameters) [31] \\
Fine-tuning & LoRA: r=32, $\alpha$=64, dropout=0.05, applied to q/k/v/o/gate/up/down\_proj \\
Trainable parameters & 66,060,288 (1.6157\%) \\
Learning rate & 8e-5, cosine decay, min\_lr\_rate=0.1, 40 warmup steps, about 3\% of the step budget (20 steps for halved groups) \\
Weight decay & 0.1 \\
Global batch size & 32 (4 GPUs $\times$ 4 per GPU $\times$ gradient accumulation 2) \\
Max length & 12,288 tokens; bf16; gradient checkpointing; no packing \\
Training steps & 1250 for full groups (32 $\times$ 1250 = 40k samples, exactly 1 epoch); 625 for halved groups (20k samples, 1 epoch); completion-only loss \\
Checkpointing and evaluation & every 50 steps; best checkpoint by eval\_loss \\
Distributed & DeepSpeed ZeRO-3 [32] \\
Hardware & 4 $\times$ NVIDIA H20 (96 GB) \\
\bottomrule
\end{tabularx}
\end{table}

The halved groups halve data and steps together: samples drop from 40k to 20k and steps from 1250 to 625, while the epoch count stays at 1 and the shape of the learning-rate schedule is untouched. The difference between halved and full groups is thus confined to the budget itself, with data volume, steps, and epochs never varying separately, and this control answers the budget part of RQ2.

The 32B scale control uses Qwen3-32B (33,298,994,176 total parameters), LoRA r=64 and $\alpha$=128, 536,870,912 trainable parameters (1.6123\%), the same learning rate of 8e-5, all other hyperparameters as in the 4B setting, and ZeRO-3 on the same 4 $\times$ H20. The 32B replication groups are written E3-32B/E4-32B/E7-32B/E8-32B, meaning that the data and steps of the corresponding 4B group are reused on 32B without change. The E number identifies a configuration only and says nothing about scale or quality; the -32B suffix is the scale marker. The 32B control covers overall matching alone and focuses on the binary direction: overall matching has the weakest baseline discrimination of the three tasks, so scale returns are most worth testing there; the 3-class setting already yields limited return at 4B and loses substantial main-class recall (see Sec. 5.2), so it is not repeated at 32B.

\subsection{Why the Three Tasks Are Trained Jointly}

Putting three tasks into one model presupposes that they are layers of one job rather than three tasks bundled together. Four observations support this.

\textbf{A capability ladder.} A recruiter's judgment runs as follows: first read which hard requirements the JD raises, then check each against resume evidence, and finally give an overall verdict. The three tasks map onto these three steps. Dimension extraction learns to identify and copy factual constraints from the text, and its output must stay close to the source with hallucination suppressed. Dimension-level matching learns to align each requirement with evidence and to state a reason. Overall matching learns to reproduce the overall decision encoded in HR behavior labels. The first two give the model representations for constraint extraction and per-item alignment, and both support the global decision even though overall matching reads the JD and resume text directly.

\textbf{Scenario pipeline and training data.} In the pipeline, the JSON output of dimension extraction is the input of dimension-level matching, whose conclusions are not tied to screening rules and are reusable elsewhere, while overall matching serves re-ranking independently and judges the same JD-resume pair at a coarser grain. Training follows the same input relation: dimension-level matching takes the output of extraction as input, except that this output comes from fixed annotation rather than from the model online, which keeps training reproducible and error bounded. The three sample spaces, however, are never reused: JD--resume pairs for dimension-level matching are sampled independently rather than drawn again from extraction samples, and overall matching pairs do not overlap with them. Joint training lets one model and one LoRA adapter serve both scenarios without maintaining a model per scenario.

\textbf{Complementary annotation.} The three tasks differ in label source and error structure: extraction has a unique JSON ground truth, dimension-level matching has teacher-agreement labels, and overall matching has noisy HR behavior labels. Signals at several granularities regularize one another and lower the risk of overfitting one annotation source; multi-view co-teaching [2] likewise lets a text view and a relation view select reliable samples from each other to suppress noise from multiple sources.

\textbf{Gradient conflict is left to the second stage.} Gradient directions of joint multi-task training may conflict [8]. The SFT stage balances them implicitly through a shared base plus LoRA and applies no explicit schedule; the RL stage handles them explicitly, reusing group-normalized advantage [14] and borrowing task-level review from CGPO [17] and task-mastery scheduling from DSCL [18], which corresponds to the four curriculum groups of Sec. 4.5.

Single-task and three-task training were not compared exhaustively. During SFT each task was also trained on its own once, and its gap to the three-task model on the corresponding task fell inside the noise band; the case for joint training rests mainly on shared input and scenario reuse, and the joint model's results per task are in Sec. 5.2.

\subsection{Unified Task Reward Function}

The three tasks share one reward specification, which is the key to aligning offline evaluation with RL training. The reward radius is $k=1$, values lie in $[-k,k]$ and are clipped at both ends; the character-similarity threshold is 0.8 and the semantic-similarity threshold is 0.9. Judged-correct in the SFT stage and the reward in the RLHF stage come from the same function, so offline metrics and the training objective do not drift apart. Before comparison, predicted and labeled JSON both pass through the same post-processing module (key normalization and the like), which removes systematic error from field naming. Rewards produced by deterministic rules rather than human preference belong to the RLVR line [15, 25, 33]: the verifier needs no extra discriminator network, and offline evaluation is homologous with the training objective by construction.

\textbf{Dimension extraction: two levels of penalty per key.} The score starts at the cap $k$ and is reduced over keys in two levels. Each penalty is located at a value element under a key in the prediction: the same element is counted at most once, and when an element appears more often in the prediction than in the label, every extra occurrence costs one full unit, whether inside one key or across keys, with no tiered conversion. The three coefficients are tested in the order $\delta_1\to\delta_2\to\delta_3$, and the first hit ends the check. Misplaced dimensions receive the $\delta_1$ discount only inside three semantically confusable pairs (language$\leftrightarrow$skill, language$\leftrightarrow$certificate, and skill$\leftrightarrow$work experience); misplacement outside these pairs, even when the same value is moved to another key, is charged at $\delta_2$ units.

Level one works inside the key intersection. If a predicted value under a key has character similarity above threshold with the label value under the same key, no penalty applies; otherwise the value costs one penalty with a three-tier coefficient. When the value has a high-similarity counterpart under another label key and the two keys form one of the three pairs above, the case is merely a misplaced dimension, a tolerable misplacement, charged $\delta_1=0.2$ units; when the value is highly similar to the JD text (a verbatim snippet or a change of a few characters), $\delta_2=0.5$ units; when it clearly departs from the text (fabricated extraction), the charge rises to $\delta_3=1.5$ units.

Level two works outside the key intersection, in two directions. Keys present in the prediction but absent from the label are charged by value in three tiers: a value with a high-similarity counterpart under another label key, where the two keys form one of the three pairs (tolerable misplacement), costs $\delta_1$ units; other misplacement costs $\delta_2$ units; a value that is a substring of the source text or highly similar to it (redundant but not fabricated) costs $\delta_2$ units; and a value clearly departing from the text (hallucinated dimension) costs $\delta_3$ units. Keys present in the label but absent from the prediction sit in the same level: if the value has a high-similarity counterpart under another predicted key, the dimension is not truly missing but tolerably misplaced, credited once at $\delta_1$ for one of the three pairs and at $\delta_2$ otherwise, and not credited again if the value was already counted elsewhere; if no such value exists, one full unit is charged.

The unit is $2k/\sum_{j\in\text{label}} n_j$, where $n_j$ is the number of valid elements of the $j$-th key, taken as the smaller of the actual count and the cap $N_j$ ($N_j=1$ when the value is a string), so that dimensions with many elements do not dilute the weight of the others; penalties inside an array are split evenly across its elements. Table 6 gives $N_j$ per dimension, and the correctness threshold for extraction is $r\ge0.99$.

\begin{table}[H]
\centering
\caption{Element caps $N_j$ per dimension.}
\label{tab:6}
\small
\resizebox{\ifdim\width>\linewidth\linewidth\else\width\fi}{!}{%
\begin{tabular}{lllllllll}
\toprule
Dimension & School type & Enrollment type & Identity & Major & Language & Certificate & Work experience & Skill \\
\midrule
$N_j$ & 1 & 1 & 1 & 1 & 1 & 2 & 3 & 3 \\
\bottomrule
\end{tabular}
}
\end{table}

\textbf{Dimension-level matching: one unit per label dimension $M$.} The score starts at the cap $k$, and each matchPoint aligned with the label is worth $2k/M$ units, reduced item by item. When the matchRes class is wrong, or a label dimension is missing from the prediction, the unit ($2k/M$) is removed. When the class is right, the item is fully correct and costs nothing if two conditions both hold: semantic similarity between matchDetail and the label is at or above threshold, and jdDetail agrees with the corresponding label content in character similarity. If one condition fails, 0.25 units ($0.5k/M$) are removed; if both fail, 0.5 units ($k/M$). A matchPoint beyond the label with no same-named label dimension counts as a hallucinated dimension and is a pure penalty of $\delta_4=1.5$ units ($3k/M$) each; when the same dimension repeats, every repeat beyond the label count costs one full unit ($2k/M$), with no further conversion. Full marks require the predicted dimensions and their counts to match the label exactly. The threshold is $r\ge0.98$.

\textbf{Overall matching: a classification reward.} Under the binary setting, agreement with the label scores $+k$ and disagreement $-k$. Under the 3-class setting, possible match acts as an abstention slot: agreement scores $+k$, disagreement $-k$, and a predicted possible match scores $0$. Under this protocol zero does not count as a correct prediction but as an invalid one, which is the direct reason why the 3-class groups sit systematically below the binary groups in pass@k (see Sec. 5.2). The abstention slot serves the offline ablation only and never enters the deployed form.

The coefficients come from a prior manual comparison of outputs from the base model, the cold-start SFT model, and the teachers, in which we counted the incidence of misplaced and hallucinated dimensions item by item on extraction and dimension-level matching. Qwen3-4B base hallucinates dimensions so heavily on the two tasks that it is nearly unusable (see Sec. 5.2); after cold start hallucination drops sharply, yet fabricated extraction and hallucinated dimensions remain to varying degrees. We therefore raise the penalty for hallucinated dimensions to $\delta_3=\delta_4=1.5$, above one full unit. A misplaced dimension usually only files extracted content under a semantically close, confusable dimension, so the information is still present and the harm to downstream judgment is far smaller than that of invented extraction or hallucinated dimensions; its penalty drops to $\delta_1=0.2$. The coefficients are empirical calibration for the current deployment setting, and a new task or base model calls for a fresh count. The method itself does not depend on the specific values.

A threshold of 0.99 is close to full marks in magnitude and still demands that dimensions be almost all correct. We avoid strict string equality because punctuation, whitespace, and order differences can persist between output and label, and the 0.8 character-similarity threshold absorbs only such minor differences; substantive errors, such as missing dimensions, misplaced dimensions, duplicated output, and non-verbatim hallucinated extraction, are already priced by the coefficients above, and any one of them pushes the reward below threshold.

\subsection{RLHF Stage}

The RL stage answers RQ4: how to choose among four curriculum strategies. The starting point is the E9 cold-start model (denoted $t_0$). On it we run four curriculum groups with GSPO [16], each trained for 4 epochs, and take epoch 4 as the final result. The four groups share $G=16$, 6,000 prompts per epoch (2,000 per task), and the same epoch budget, so rollout volume is identical and curriculum differences are not confounded with sampling volume. Curriculum prompts come from the annotated pool that also feeds SFT, do not overlap the SFT training set, and share no sample with OOT evaluation.

\textbf{Sequence-level importance ratio.} Unlike PPO/GRPO implementations that keep a token-level ratio, we define the importance ratio at the sequence level (Eq. 1), so that every token of an output shares one weight:

\begin{equation}
s_i(\theta)=\left(\frac{\pi_\theta(y_i\mid x)}{\pi_{\text{old}}(y_i\mid x)}\right)^{1/|y_i|}
\label{eq:1}
\end{equation}

The policy objective is Eq. 2, with $\hat A_i$ the group-normalized advantage:

\begin{equation}
\mathcal{J}(\theta)=\mathbb{E}\left[\frac{1}{G}\sum_{i=1}^{G}\min\big(s_i\hat A_i,\ \operatorname{clip}(s_i,1-\epsilon,1+\epsilon)\hat A_i\big)\right]
\label{eq:2}
\end{equation}

The reward likewise takes the correctness of the whole output as its unit, matching the unit of the ratio, so overall correctness need not be apportioned to individual tokens. Output length differs widely across the three tasks (on average about 8/46/221 tokens; see Sec. 5.6), and the sequence-level ratio absorbs length normalization into the ratio itself, so one clipping range and one learning rate serve all tasks without per-length tuning. Dimension-level matching produces the longest output, and the variance of its ratio decays as $O(1/|y_i|)$ with length, so long outputs are not over-weighted; for a judgment task of about 8 tokens, sequence-level and token-level ratios are nearly equivalent.

\textbf{Step-level task mixing.} Each optimization step draws a batch from a single task, and tasks are never mixed within a batch. Tasks are chosen by weighted random sampling proportional to their remaining batch units rather than by fixed rotation, with a cap on consecutive steps: at most 3 optimization steps from the same task, after which step 4 is forced to switch by proportional sampling over the others unless they are exhausted. Consumption across the three tasks stays 1:1:1 per epoch.

Training uses num\_generations=16, sampling temperature 1.0, $\beta$=0.01, and GSPO clipping at $\epsilon=3\times10^{-4}$. The $\varepsilon$ is two to three orders of magnitude narrower than the 0.2 common in PPO because sequence-level ratios concentrate near 1 and deviate by about $1/\sqrt{|y|}$ of the token-level ratio, so the clipping range must narrow to remain binding. The learning rate follows cosine decay to 0.1 of peak. Rollouts are always direct no-CoT output, scored on the fly by the reward of Sec. 4.4; no CoT is produced at any point, consistent with the deployed form.

\textbf{Difficulty tiers.} For each prompt we sample 32 outputs from $t_0$ and score them with the corresponding reward, count how many reach the correctness threshold ($k$), and take the empirical pass rate $\hat p=k/n$, with $n$ the number of valid outputs for that sample (a few samples give 30 or 31 after parse failures and are normalized by their own $n$). Samples with $k=n$ (mastered) and $k=0$ (hopeless) have nearly identical within-group rewards and very weak advantage signal, so they are dropped, following the dynamic sampling of DAPO [15]. The rest are split into hard, medium, and easy by proportional cut points on $\hat p$. Cut points are calibrated on $t_0$'s learnable pool and then frozen as proportions independent of sample count and epoch, so the same cut points carry the same meaning at 16 and 32 samples (Table 7).

\begin{table}[H]
\centering
\caption{Difficulty cut points for the three tasks.}
\label{tab:7}
\small
\resizebox{\ifdim\width>\linewidth\linewidth\else\width\fi}{!}{%
\begin{tabular}{llll}
\toprule
Task & hard & medium & easy \\
\midrule
Dimension extraction & $\hat p\le0.4375$ ($k\le14$) & $0.4375<\hat p\le0.6875$ ($k=15$--$22$) & $\hat p>0.6875$ ($k=23$--$31$) \\
Overall matching & $\hat p\le0.3125$ ($k\le10$) & $0.3125<\hat p\le0.6875$ ($k=11$--$22$) & $\hat p>0.6875$ ($k=23$--$31$) \\
Dimension-level matching & $\hat p\le0.3125$ ($k\le10$) & $0.3125<\hat p\le0.5625$ ($k=11$--$18$) & $\hat p>0.5625$ ($k=19$--$31$) \\
\bottomrule
\end{tabular}
}
\par\smallskip{\footnotesize\raggedright\setlength{\parindent}{0pt} Note: The parenthesized k ranges are the equivalents at 32 samples. Sampling inside a tier uses a two-stage strategy of job-family coverage plus proportional allocation: one sample per fine-grained job type first, so that as many families as possible enter, and the remaining slots allocated by largest remainder in proportion to each family's candidate volume without altering natural shares. Overall matching has an imbalanced class distribution, so another balance layer splits slots at match:no-match $\approx$ 1:1, with the same two-stage sampling inside each class.\par}
\end{table}

Difficulty is calibrated with 32 samples while training groups hold 16, and the two are independent: the former stabilizes $\hat p$, the latter is GSPO's group size.

\textbf{Four curricula.} The four groups turn on two comparison axes: RL1$\to$RL2/RL3 changes only the order in which samples appear, and RL1$\to$RL4 changes whether the training distribution is refreshed with model state. Conditions are in Table 8.

\begin{table}[H]
\centering
\caption{Experimental conditions of the four curricula.}
\label{tab:8}
\small
\begin{tabularx}{\linewidth}{@{}>{\raggedright\arraybackslash}p{1.75cm} >{\raggedright\arraybackslash}p{2.5cm} >{\raggedright\arraybackslash}p{2.5cm} >{\raggedright\arraybackslash}p{3.3cm} >{\raggedright\arraybackslash}X@{}}
\toprule
Group & Difficulty labels & Sample source & Per-epoch difficulty mix and order & Difference from RL1 \\
\midrule
RL1 random & calibrated once on $t_0$ & one file, reused for 4 epochs & easy:medium:hard = 1:1:1, fully shuffled & --- (reference) \\
RL2 easy-to-hard & as RL1 & as RL1 (same multiset) & three phases 70/20/10 $\to$ 20/60/20 $\to$ 10/20/70 & order of appearance only \\
RL3 hard-to-easy & as RL1 & as RL1 (same multiset) & mirror of RL2, three phases reversed & order of appearance only (reversed) \\
RL4 adaptive & re-calibrated each epoch with 32 samples from the previous checkpoint & resampled each epoch from the full candidate pool & 80\% with $\hat p\in[0.2,0.8]$, 20\% from both tails & whether the training distribution is refreshed with model state \\
\bottomrule
\end{tabularx}
\par\smallskip{\footnotesize\raggedright\setlength{\parindent}{0pt} Note: Training hyperparameters, epoch count, and per-epoch sample size are identical across the four groups.\par}
\end{table}

The two comparison axes are as follows. RL1 is the reference; RL1$\to$RL2/RL3 changes only the order in which samples appear (the epoch-aggregate difficulty mix is 1:1:1 in all three, i.e., three permutations of one multiset); RL1$\to$RL4 changes whether the training distribution is refreshed with model state, through three operations: re-calibrating difficulty, re-selecting the interval at $\hat p\in[0.2,0.8]$ inside a tier, and rotating samples. RL4's first epoch uses exactly the same training file as RL1 (same samples, same shuffle), and differences start at epoch 2.

RL4's main interval $\hat p\in[0.2,0.8]$ corresponds to $k=7$--$25$ at 32 samples, with half of each tail ($k\le6$ and $k\ge26$) kept to maintain difficulty pressure; re-calibration runs over the full candidate pool, including samples then marked mastered or hopeless, so the sampled set shifts with model state each round instead of being reshuffled within the previous 6,000. RL2/RL3 keep the two-stage sampling of job-family coverage plus proportional allocation inside each phase, with no extra shuffling, so file order is consumption order.

Correctness follows Sec. 5.1 ($r\ge0.99$ for extraction, $r\ge0.98$ for dimension-level matching, label equality under the binary setting for overall matching), so SFT and RL results can be paired sample by sample. Training pools and both test sets are strictly disjoint in jobid and resumeid; test samples take part in no rollout, difficulty calibration, or sampling; and curriculum prompts come from 2025 training data (same source as SFT, excluding the January--June 2026 test samples), so the OOT setup of Sec. 4.1.1 still holds in the RLHF stage.

\section{Experiments and Online Deployment}

\subsection{Evaluation Protocol}

All three tasks share the 1,063-sample OOT set in the SFT stage (time window and stratification in Sec. 4.1), and every group is evaluated under no-CoT inference, consistent with the deployed form; CoT groups are trained on chain-carrying data but have CoT switched off at evaluation. Evaluation covers domain metrics for the three tasks only and adopts no general benchmark such as MT-Bench: the artifact is a domain module deployed as a LoRA adapter, mounted only on matching routes and never used for open dialogue, so general ability stays with the base or with other adapters. The RL stage keeps the same correctness rule and swaps in the expanded set of Sec. 4.1.1 plus the 4,093 classification samples; see Sec. 5.5.

\textbf{pass@k.} Each sample draws $n=256$ outputs, and pass@k is computed with the unbiased estimator of Eq. 3 [34], reported for $k\in\{1,16,64,128,256\}$:

\begin{equation}
\text{pass@}k=1-\frac{\binom{n-c}{k}}{\binom{n}{k}}
\label{eq:3}
\end{equation}

where $n$ is the number of draws per item and $c$ the number judged correct.

\textbf{Correctness rule.} The three tasks share one correctness protocol but compare different objects. Overall matching compares class labels directly; under the 3-class setting a predicted possible match scores 0 and acts as abstention (still counted in $n$, not counted as correct). Dimension extraction and dimension-level matching do not compare label strings but score item by item with the reward of Sec. 4.4: predicted and labeled values pass the same JSON post-processing for key normalization before comparison, the thresholds are $r\ge0.99$ for extraction and $r\ge0.98$ for dimension-level matching, and no partial credit is given. The reward function is shared with the RLHF stage, so offline scoring and training reward follow one protocol.

\textbf{Overall matching as a classification task.} Of the three tasks only overall matching is a classification task whose output is a single class label, so two accuracy-type metrics are added; extraction and dimension-level matching are structured generation tasks that report pass@k only and do not involve the symbols below. $P_1$ is the overall exact-match rate, the same protocol as pass@1 of overall matching on a different sample set:

\begin{equation}
P_1=\frac{1}{N}\sum_{i=1}^{N}\mathbf{1}\left[\hat{y}_i=y_i\right]
\label{eq:4}
\end{equation}

where $N$ is the number of samples, $\hat{y}_i$ the class of one sampled output, and $y_i$ the label; under the 3-class setting possible match corresponds to no ground truth and always counts as wrong, so $P_1$ reads directly as accuracy under either label space. $P_2$ is computed on the two main classes only, removing samples predicted as possible match from the denominator:

\begin{equation}
P_2=\frac{\sum_{i:\,\hat{y}_i\neq\text{possible match}}\mathbf{1}\left[\hat{y}_i=y_i\right]}{\sum_{i:\,\hat{y}_i\neq\text{possible match}}1}
\label{eq:5}
\end{equation}

Its denominator shrinks as abstention grows: the more the model abstains, the smaller the denominator and the more easily $P_2$ is overstated. It therefore serves as a diagnostic and is never compared across configurations.

\textbf{Evaluation input and denominator.} The test set was filtered at construction, every sample carries a valid extraction annotation, and the three tasks share the same 1,063 samples, so no extraction failure can shift the denominator. Dimension-level matching is evaluated as an independent task: its extraction input is a single validated-correct output shared by all groups rather than human ground truth, so the column reflects dimension-level matching ability alone and carries no upstream extraction error; online deployment still cascades the two as a pipeline.

\textbf{Base baseline.} The untuned original Qwen3-4B serves as the zero-shot baseline: no LoRA, no few-shot, the same main template and sampling parameters as the fine-tuned groups, the same no-CoT inference, and the binary setting for overall matching.

\textbf{Classification metrics and significance.} Overall matching reports the pass@1 confusion matrix on the 4,093 stratified samples, with precision, recall, and F1 per class. At $n=1{,}063$ the standard error (SE) of a binomial proportion is about $\pm$1.5 pp, and about $\pm$0.8 pp on the 4,093 set; differences within one SE are not read as effects. For gaps within 2.5 pp we follow the recommendation of [35] and recheck with a per-sample paired McNemar test [36] (see Sec. 5.2 and Appendix C).

\subsection{Main Ablation Results (RQ1: How Should CoT and Label Space Be Chosen?)}

The main ablation runs a 2$\times$2 comparison over CoT (present or absent) $\times$ label space, plus the mixed configuration E9 that assigns inference mode per task. Full pass@k values are in Table A.1 of Appendix A, and Fig. 3 shows the main results as bars.

\begin{figure}[htb]
\centering
\includegraphics[width=\linewidth]{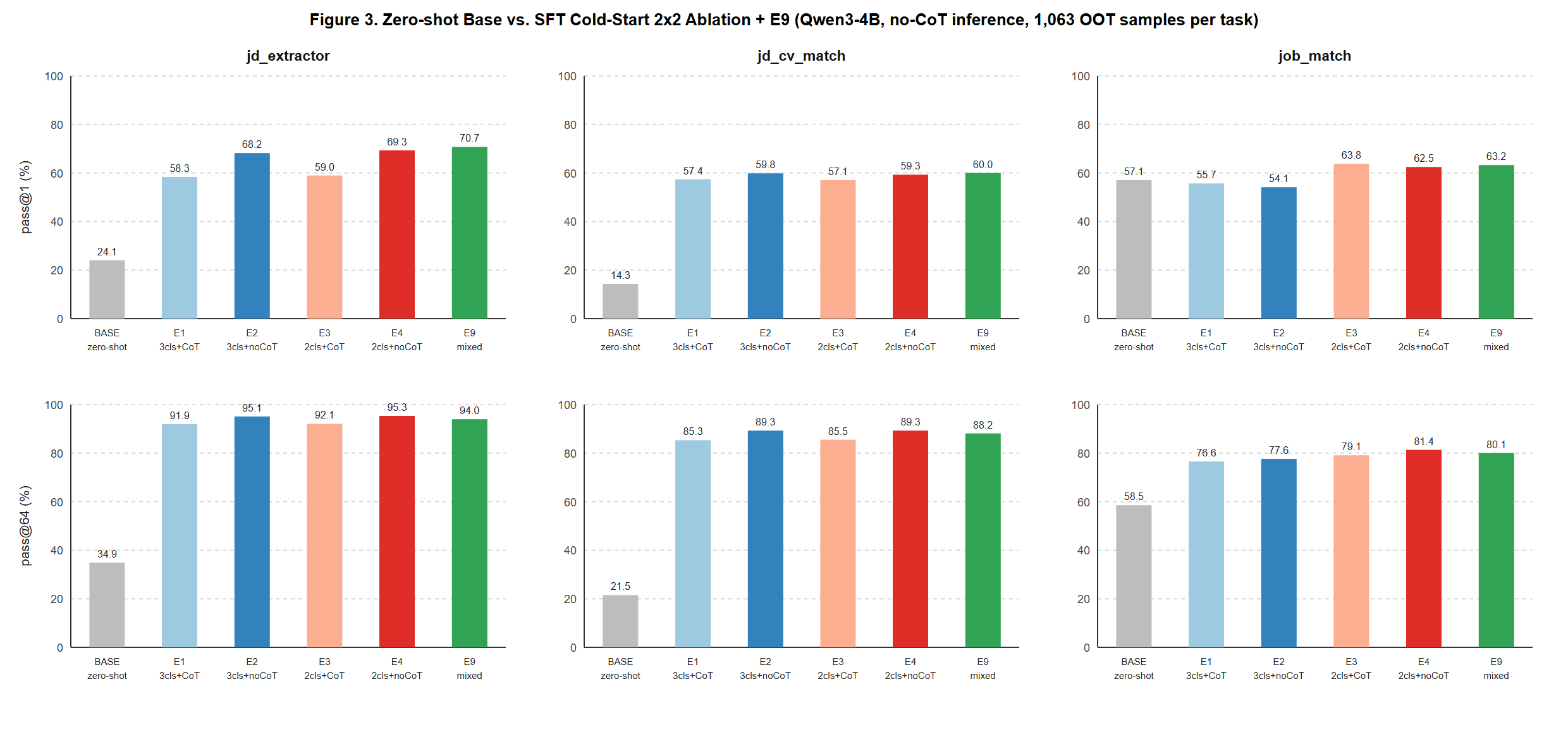}
\caption{Main ablation results: pass@1 and pass@64 of BASE, E1--E4, and E9 on the three tasks. BASE for overall matching uses the binary setting and is not directly comparable with the 3-class groups.}
\label{fig:3}
\end{figure}

\textbf{Base baseline.} Untuned Qwen3-4B reaches pass@1 of 24.08/14.33/57.07 on the three tasks, while the recommended E9 reaches 70.74/60.02/63.22, higher by 46.66/45.69/6.15 pp; by pass@256 the gaps widen to 58.10/67.56/21.57 pp. The two kinds of gap differ in nature. On the two structured tasks the gap reflects an absolute capability difference. On overall matching the pass@1 gap is small only because the base already reaches 57.07 through majority-class bias: as Table 9 shows, it labels 89.9\% of samples as match, with negative-feedback recall of only 0.1585. What fine-tuning repairs is the direction of discrimination, not surface accuracy: negative-class F1 rises from 0.262 to 0.640 and negative-feedback recall from 0.159 to 0.657. The slope of pass@k is another marker: from k=1 to k=256 the base gains only 13.02/9.17/1.70 pp, against 24.46/31.04/17.12 pp for E9, so the zero-shot model has very low output diversity and fine-tuning improves discrimination and sampling coverage at once.

\begin{table}[htbp]
\centering
\caption{Classification metrics for overall matching (4,093 stratified samples, pass@1).}
\label{tab:9}
\footnotesize
\begin{tabular}{lllll}
\toprule
Configuration & Class & Precision & Recall & F1 \\
\midrule
\multirow{2}{*}{BASE (zero-shot)} & no-match & 0.7542 & 0.1585 & 0.2619 \\
 & match & 0.5481 & 0.9518 & 0.6957 \\
\multirow{2}{*}{E1 (3-class + CoT)} & no-match & 0.6489 & 0.5671 & 0.6052 \\
 & match & 0.6753 & 0.5883 & 0.6288 \\
\multirow{2}{*}{E2 (3-class + no-CoT)} & no-match & 0.6128 & 0.5995 & 0.6061 \\
 & match & 0.6532 & 0.5326 & 0.5867 \\
\multirow{2}{*}{E3 (binary + CoT)} & no-match & 0.6318 & 0.6203 & 0.6260 \\
 & match & 0.6518 & 0.6629 & 0.6573 \\
\multirow{2}{*}{E4 (binary + no-CoT)} & no-match & 0.6259 & 0.5904 & 0.6076 \\
 & match & 0.6372 & 0.6709 & 0.6536 \\
\multirow{2}{*}{E9 (mixed)} & no-match & 0.6242 & 0.6567 & 0.6400 \\
 & match & 0.6635 & 0.6313 & 0.6470 \\
\bottomrule
\end{tabular}
\par\smallskip{\footnotesize\raggedright\setlength{\parindent}{0pt} Note: The overall exact-match rate $P_1$ on the 4,093 samples is 0.5690 for BASE, 0.5781 for E1, 0.5649 for E2, 0.6423 for E3, 0.6321 for E4, and 0.6435 for E9, the highest among SFT groups. The baseline accuracy is respectable only because it labels 89.9\% of samples as match: negative-feedback recall is 0.1585 and negative-class F1 is 0.262, against 0.657 and 0.640 for E9. The 3-class groups also predict possible match (E1 on 522 samples, E2 on 434), a class that carries no weight in production. The full confusion matrices are in Appendix C.\par}
\end{table}

\textbf{Inference mode depends on the task.} On dimension extraction and dimension-level matching, no-CoT is consistently better. Dimension extraction gains 10.4 pp at pass@1 in the binary pair (E4 over E3) and 9.9 pp in the 3-class pair (E2 over E1), and still leads by 1.6--5.3 pp at k$\ge$16: the task is a tightly constrained structured extraction, and CoT's free-form reasoning drifts away from the JSON ground truth. Dimension-level matching gains 2.2--2.5 pp at pass@1, widening to about 3.6--5.1 pp at k$\ge$16.

\textbf{Overall matching is the only task where CoT has a small edge, and the edge is not significant.} With CoT training data, overall matching gains only 1.32 pp at pass@1 (E3 over E4) and 1.60 pp (E1 over E2), inside the noise band of n=1,063 ($\pm$1.5 pp; paired McNemar p=0.402 and 0.287), and the ranking reverses at k$\ge$16. E9 therefore keeps CoT data for overall matching alone. Training data with CoT is not the same as CoT at inference: evaluation and deployment both disable CoT, and the one-to-two-order-of-magnitude cost in Sec. 5.6 applies only to inference that actually switches CoT on. CoT training data is also more fragile when the training budget shrinks (see Appendix A).

\textbf{Class space: the third class dilutes main-class recall.} On overall-matching pass@1 (1,063 samples), the binary setting is clearly better than the 3-class setting: E4 beats E2 by 8.37 pp and E3 beats E1 by 8.09 pp (paired McNemar p<0.001 in both). Class-level evidence for this gap comes from the 4,093 classification samples: after removing the undecided class, match recall rises from 0.5326/0.5883 to 0.6709/0.6629, a gain of 7.5--13.8 pp, at a cost of only 1.6--2.4 pp in match precision.

\textbf{The cost does not spill over to the other two tasks.} Dimension extraction and dimension-level matching output a structured JSON and per-dimension verdicts, neither of which contains possible match. The 3-class and binary groups differ only in the overall-matching label space and the extra 2 portions (see Sec. 4.1.3). Their data lines for extraction and dimension-level matching are identical, and measured pass@1 differs by only $\pm$1.1 pp, inside the noise band. The 3-class setting therefore does not drag the other two tasks down through shared parameters; all the damage from the third class happens inside the overall-matching decision. A 4B model cannot resolve the fine boundary between match and possible match, and the third class only dilutes the discrimination signal of the main classes.

\textbf{Mixed configuration E9: best on the structured tasks, level with the best 4B group on overall matching.} E9 has the highest pass@1 on extraction and dimension-level matching (70.74/60.02) and the highest $P_1$ among SFT groups (0.6435); on overall matching its pass@1 is 63.22, within one SE of the 1,063-sample set ($\pm$1.5 pp) of E3 (63.78) and E4 (62.46). Relative to E4, E9 gains +1.41/+0.75/+0.76 pp on the three tasks, each inside the noise band, yet the direction agrees across all three; at the same time E9's pass@256 is lower than E4's on every task, a pattern of higher single-shot hits with narrower coverage. Weighing the three-task average and the highest $P_1$ on 4,093 samples, we still fix E9 as the recommended SFT configuration and the RL starting point, since RL needs a policy starting point with higher single-sample quality rather than broad coverage; E4 is kept as the pure no-CoT control.

\textbf{pass@16 already releases most of the sampling potential.} Overall matching under E4 rises from 62.46\% to 79.30\%, and pass@16 to pass@256 adds only 2.45 pp; the remaining errors concentrate in knowledge blind spots that 256 samples cannot correct, not in randomness, and that is exactly what the RLHF stage targets.

\textbf{Paired tests support only class space as a first-order factor.} Per-sample McNemar tests on pass@1 over the same OOT samples (all 17 pairs in Appendix C) give p<0.001 for both class-space pairs (E3 over E1, 119:43; E4 over E2, 137:58), and E9 over E2 is also significant (126:40, p<0.001); every other gap below 2.5 pp is non-significant. This is formal statistical support for reading class space as a first-order term while CoT and scale bring no significant gain.

\subsection{Training Budget and Model Scale (RQ2: How Do Budget and Scale Affect the Three Tasks?)}

The halved groups cut samples and optimization steps together (40k/1250 $\to$ 20k/625, with epoch count and the shape of the learning-rate schedule unchanged; see Sec. 4.2), so they measure the marginal return of the training budget rather than that of data volume alone. The scale control fixes data and steps and changes only model capacity, comparing 4B with 32B on overall matching. Full numbers are in Appendices A and B, and Fig. 4 shows the two paired comparisons.

\begin{figure}[htb]
\centering
\includegraphics[width=\linewidth]{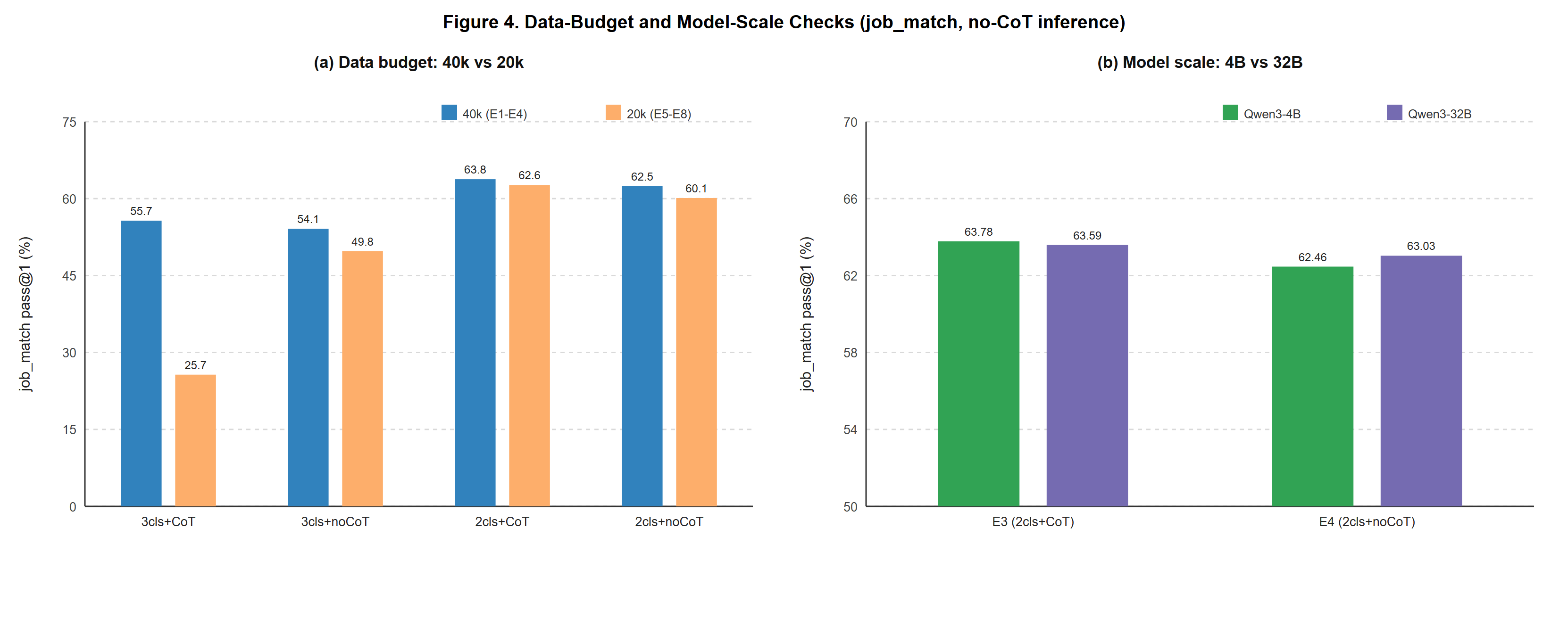}
\caption{Training-budget and model-scale comparisons (overall matching, no-CoT inference): (a) budget pairs for 4B (E1--E4 with E5--E8); (b) scale pairs for 4B against 32B (E3, E4).}
\label{fig:4}
\end{figure}

\textbf{Halving the budget: no-CoT stays robust, CoT collapses on the structured tasks.} No-CoT groups (E6, E8) lose 2.3--9.3 pp of pass@1 (overall matching $-$4.33/$-$2.35, dimension-level matching $-$6.68/$-$7.06, extraction $-$8.65/$-$9.31), but the loss concentrates in single-shot hits: at k$\ge$16 the drop is only 0.4--4.1 pp on dimension-level matching and extraction, and overall matching actually overtakes the full groups from pass@16, by 5.1--6.2 pp for E6 and 8.0--8.3 pp for E8 (E8 gives 87.30--89.75 from pass@16 to pass@256, E4 79.30--81.75).

\textbf{The CoT degradation is task-specific.} After halving, extraction under E5/E7 is 31.89/32.27, about 26--27 pp below the full groups E1/E3 (58.33/58.98); dimension-level matching is 37.82/38.66, about 18--20 pp below 57.38/57.10. pass@256 is also 20--25 pp lower, a systematic loss of capability. On overall matching, E7 keeps pass@1 of 62.65\%, only 1.13 pp below E3, and pass@256 only 4.14 pp lower, so it is basically usable. The claim that CoT must collapse when halved therefore does not hold; what collapses are the tasks whose output is a multi-field structured sequence.

\textbf{The undecided class turns data shrinkage into abstention collapse.} E5, which keeps the undecided class, collapses on all three tasks (overall matching pass@1 25.68\%, pass@256 39.79\%, the mean of two independent repeats); 62.1\% of its 4,093 predictions fall into possible match, which is abstention collapse rather than ordinary degradation. The undecided class, CoT, and halved data act together as the direct cause of failure.

\textbf{A lower pass@1 with higher coverage is distribution dispersion, not a capability gain.} This pattern of the halved no-CoT group on overall matching reproduces at 4B (overtaking by 5.1--8.3 pp at k$\ge$16), stays directional but narrows at 32B (+3.6 to +4.4 pp), and does not appear on extraction or dimension-level matching. It has two possible sources: the full model concentrates probability mass more tightly on the correct option, so pass@1 is higher and the marginal return at high k saturates earlier (peak concentration); or the halved model underfits minority classes and noisy labels, producing flatter outputs in which the correct option falls into the tail, so single-shot hits fall while repeated sampling still covers it (distribution dispersion).

\textbf{Answer-distribution entropy points to dispersion.} Entropy measures how scattered the 256 sampled answers are for the same prompt (Eq. 6):

\begin{equation}
H=-\sum_c \hat{p}_c\log\hat{p}_c
\label{eq:6}
\end{equation}

where $\hat{p}_c$ is the frequency of answer $c$ among the 256 samples; the higher $H$, the more scattered the answers. A halved model that answered steadily wrong, pressing probability onto a few wrong options, would show lower entropy; measured mean entropy is 0.42 for E8, above 0.28 for E4, the opposite direction. The halved model answers diffusely rather than wrongly: the correct answer is diluted across a wider distribution, hard to hit once and still reachable over several draws. The halved CoT group E7 responds differently: its entropy is 0.16, below 0.21 for E3, and its answers are more concentrated, the peak-concentration pattern. Under the same halving, the no-CoT group's answers scatter and coverage rises while the CoT group's answers tighten and coverage falls. Halving alone does not decide the direction; the presence of CoT in the training data does.

\textbf{The dispersion comes from insufficient capacity.} At 32B the entropy gap between E8-32B and E4-32B is only 0.06 (0.14 at 4B), and the coverage advantage narrows in step, so the pattern stems from underfitting at 4B and fades as capacity grows.

\textbf{Model scale: 32B brings no consistent gain.} The 32B control covers overall matching only; at equal data and steps, the pass@1 difference of 32B against its 4B counterpart ranges from $-$1.03 to +2.54 pp (mean +0.47), with the sign flipping across groups, and no per-sample paired test is significant ($p\ge0.146$, Table C.2). On the 4,093-sample $P_1$ all four groups are slightly and consistently higher (+0.47 to +2.13, mean +1.20), yet even the upper bound falls short of two pp, out of proportion to an eightfold parameter increase. The best 32B configuration, E3-32B, reaches pass@1 of 63.59\%, level with E3 at 4B (63.78\%). With the right training configuration, a small model shows no scale gap on this task.

\subsection{Online Deployment Validation (RQ3: Where Should the LLM Intervene in Re-Ranking, and Where Is the Boundary?)}

\textbf{The evaluation asks about in-band increment, not overall precision.} Production re-ranking already reaches AUC 0.833 against HR positive feedback, with good bucket calibration: the positive-handling rate inside a bucket rises monotonically from 0.9\% in the lowest bucket to 97.0\% in the highest (13.4\% at bucket 0.10, 32.4\% at 0.30, 50.9\% at 0.50, 72.6\% at 0.70; only the transitions 0.03$\to$0.04 and 0.05$\to$0.06 dip by less than 1.5 pp). The re-ranking score is already a strong signal within its own remit, so the reasonable expectation for an LLM is not higher overall accuracy but finer resolution in the segments where re-ranking cannot separate candidates. This section therefore sets overall discrimination aside and measures \textbf{in-band gain} only: within one segment, we compare the number of positives the LLM selects with the number the re-ranker's own top-k selects.

\textbf{Sample and protocol.} The test uses 38,254 online paired samples, all from the conventional online re-ranking stage, bucketed by the production re-ranking score probs\_cvr into 18 buckets below 0.7. These samples do not overlap the OOT evaluation sets of Sec. 5.2, 5.3, and 5.5: the time window is the same (January--June 2026), but sampling batch, sample selection, and correctness protocol all differ. This section selects no model and reports no pass@k; it diagnoses the distribution of production data, so leakage is not at issue.

\textbf{Placement criterion: effective inside a band, limited across bands.} In the pCVR segments 0.1--0.3, 0.3--0.5, and 0.5--0.7, the deployed model RL4 picks up 52, 107, and 27 additional positives under equal-volume selection; the 0.01--0.1 segment gains least (+15), and the 0.7--0.9 segment turns negative ($-$34); within 0.01--0.5 the total is +174 positives, equal to 3.3\% of the positives in that band and 1.7\% of all positives. The increment sits exactly in the blind spot of the re-ranking score: probs\_cvr alone gives AUC 0.833, which rises to 0.839 when RL4's verdict is fused in ($\Delta$=+0.0060); fusing SFT gives 0.837, and fusing the untuned base leaves 0.833 ($\Delta$=0), so the base verdict carries no orthogonal information at all. With the re-ranking segment fixed, RL4's within-segment AUC is 0.52--0.59 in each segment from 0.1 to 0.9 and drops to 0.467 at $\ge$0.9, so the residual signal really lives inside the band. Production therefore applies in-band weighting only and never changes the order across segments.

\textbf{Why the lower bound is 0.01 rather than 0.} Sample volume and gain are unevenly distributed: pCVR<0.3 holds 65.5\% of samples yet contributes only 29.6\% of positives, so allocating intervention strength by sample count would over-weight a low-value region. Production accordingly weights inside pCVR$\in$[0.01, 0.5] (the shaded region in Fig. 5(a)); the lower bound is not 0 because samples with pCVR<0.01 are only 3.6\% of the total with a positive rate of 0.93\%, and this segment mostly fails the hard thresholds of the job-family admission rules and ranks low, leaving nothing for weighting to act on.

\begin{figure}[htb]
\centering
\includegraphics[width=0.82\linewidth]{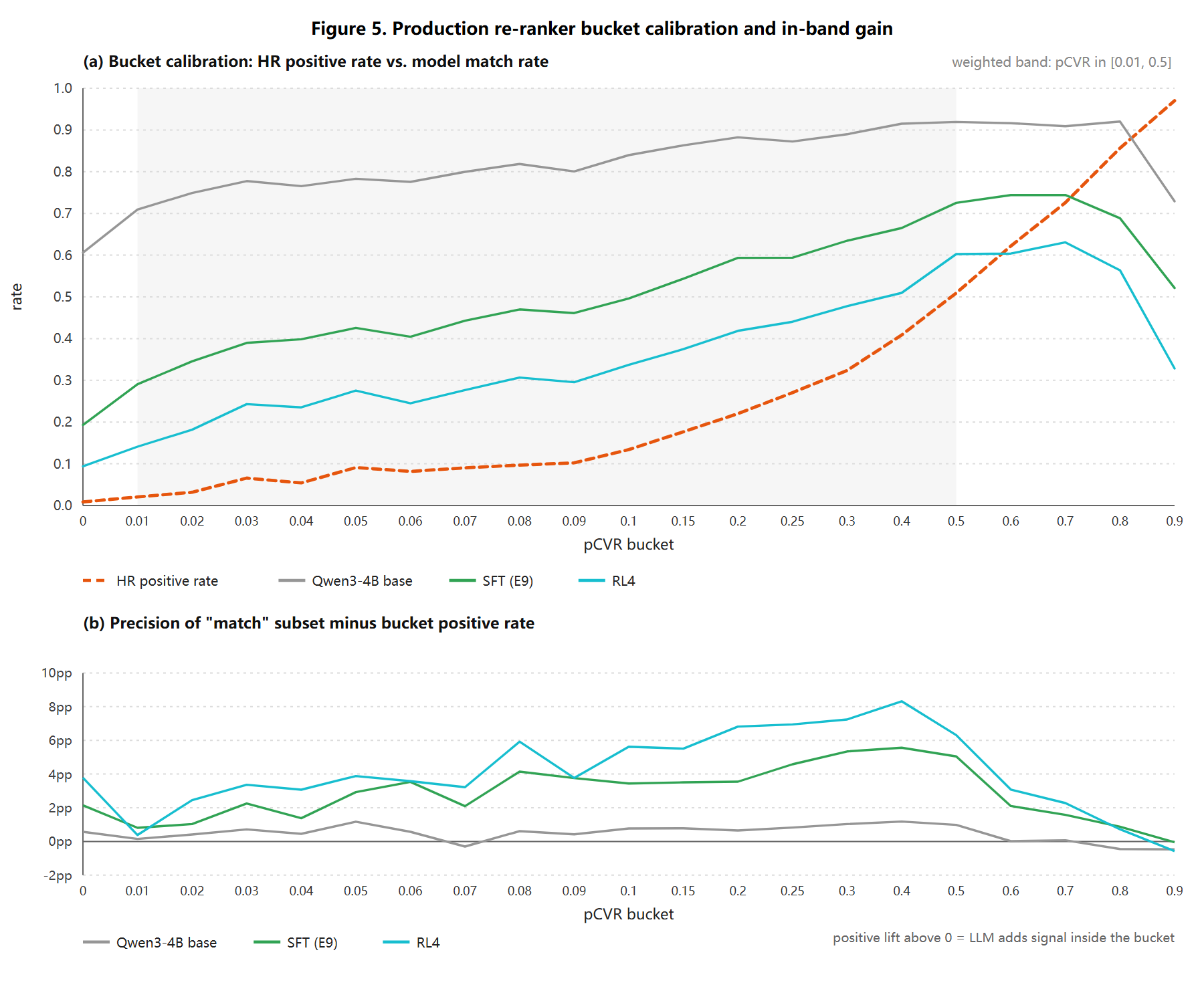}
\caption{Production re-ranker bucket calibration and in-band gain: (a) positive-handling rate per bucket and the match-call rate of the three models, with the weighted band shaded; (b) precision of the LLM's match subset minus the true positive rate inside the bucket.}
\label{fig:5}
\end{figure}

\textbf{In-band gain comes from post-training.} Taking the true positive rate inside a bucket as the baseline, the precision of the LLM's match subset is positive on all 18 buckets with pCVR$\le$0.7 (that is the coverage of positive gain; the intervention interval remains 0.01--0.5), peaking at buckets 0.30--0.50 (SFT +5.1 to +5.6 pp, RL4 +6.3 to +8.3 pp), falling to +0.7 to +0.9 pp at bucket 0.8, and turning negative at bucket 0.9 (RL4 $-$0.6 pp); the untuned base stays within $\pm$1.2 pp on every bucket with an unstable sign. At the model level, the match-call rate on evaluable samples (share predicted as match) is 83.1\% for the base, 52.6\% for SFT, and 37.1\% for RL4, with precision of 28.3\%, 34.7\%, and 38.4\% and balanced accuracy of 0.534, 0.608, and 0.611. The RL increment again takes the form of suppressing the propensity component while keeping the discriminative signal inside the band, consistent with Sec. 5.2 and Sec. 5.5.

\textbf{Two-month A/B: a zero global mean from mutually cancelling job families.} The experiment ran for two months from August with an unchanged model version; the treatment group scores with the LLM and the original re-ranker jointly, the control group uses the original re-ranker alone, and traffic is split randomly by layer (Fig. 6). Month by month, the between-group difference in the global HR positive-handling rate\footnote{Positive-handling rate = HR positive feedback / valid handling; negative-handling rate = HR negative feedback / valid handling; valid handling = positive feedback + negative feedback + undecided after handling; invitation-to-application rate = applications / invitees.} is +0.19 pp in August (p=0.28) and $-$0.23 pp in September (p=0.39), with a difference-in-differences of $-$0.42 pp (p=0.19), so the global average effect is zero. This zero is of the same order as the small positive gain estimated offline (+174 positives, about 1.7\% of all positives), which indicates mutual cancellation of positive and negative job families rather than measurement failure: stable gain concentrates in soft-semantic-intensive families (e.g., sales, customer service, administrative support), with a relative lift of 7\%--28\%, while stable loss concentrates in hard-skill standardized families (e.g., software engineering, mechanical engineering, operations), with a relative change of $-$8\% to $-$24\%. The two sets differ in direction; selection requires the same sign in both months, a CMH test p<0.05, and an absolute relative change $\ge$3\%. Their directions and magnitudes are compatible with the zero global value: if soft-semantic families take more than half of the traffic, traffic-weighted gains and losses cancel to the near-zero level observed. The specific list of job families and per-group values are internal company information and are not disclosed.

\begin{figure}[htb]
\centering
\includegraphics[width=0.82\linewidth]{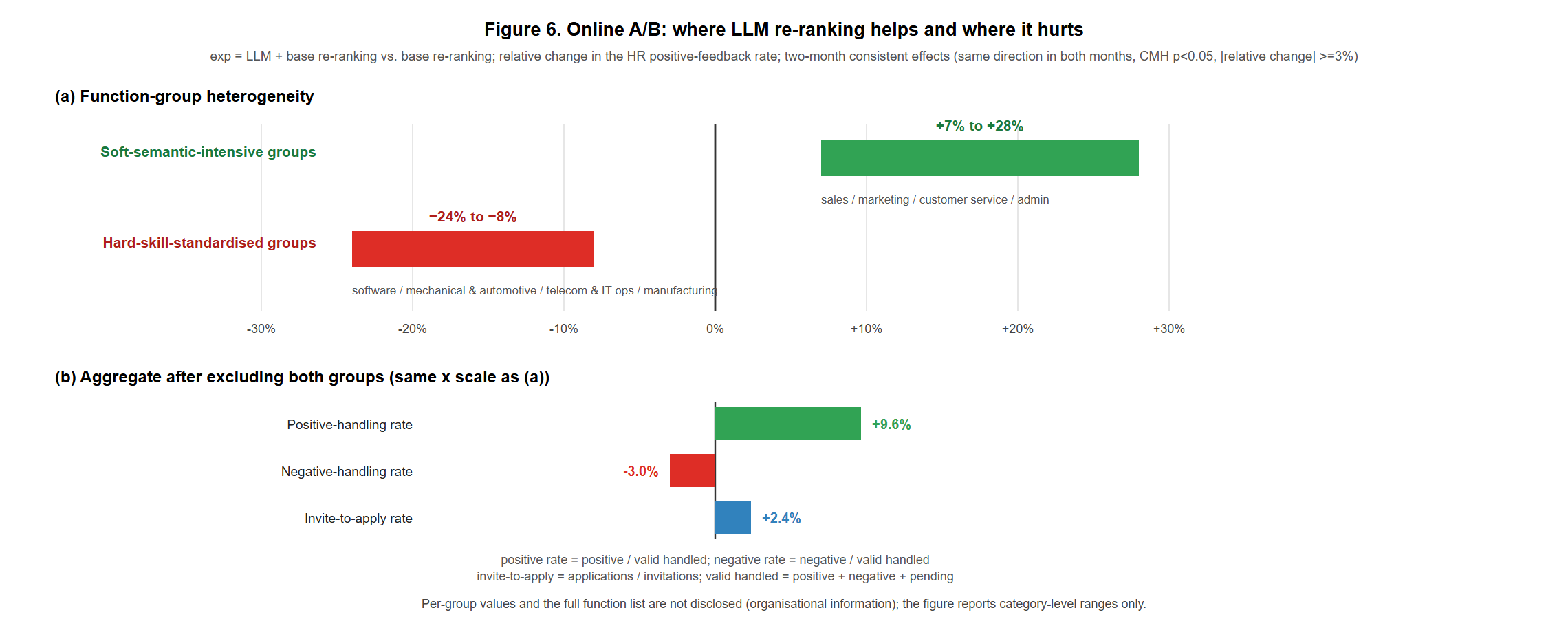}
\caption{Job-family-level effects of the online A/B test: relative change intervals for the soft-semantic and hard-skill families, and the aggregate metrics after both sets are excluded (about one month of observation).}
\label{fig:6}
\end{figure}

\textbf{Removing the two family types flips the aggregate positive.} After excluding the traffic of these two job-family types under the new rule and observing for about one more month, all three metrics on the remaining traffic move positively: HR positive-handling rate +9.6\%, negative-handling rate $-$3.0\%, and invitation-to-application rate +2.4\% (relative changes).

These results come from a post-hoc subset analysis: subsets were defined after observing the direction, no multiple-comparison correction was applied, and effect sizes may be overstated, so they serve as directional evidence only. The offline samples carry no job-family field, so the effect cannot be re-checked offline either.

\textbf{Mechanism and practical implications.} Soft-semantic traits (communication, service orientation, sense of responsibility, resume stability, directional fit) have a long tail that cannot be enumerated, and keyword or statistical re-ranking struggles to capture them, so the LLM's textual semantics add most here. Hard skills (programming languages, frameworks, certificates, years of experience) are highly standardized and already fully captured by the original re-ranker from both text and behavioral signals; an LLM may instead rank a resume that reads similar but fails a hard condition higher, raising HR negative feedback. The LLM therefore redistributes matching quality across job families rather than lifting it globally; the right rollout intervenes differently by job family, and for hard-skill families the next step is to add user behavioral traces rather than to push harder on the text side.

\textbf{Offline and online metrics do not convert into each other.} The A/B compares LLM + re-ranker against the re-ranker alone and measures the increment from introducing this signal, not the return from iterating the re-ranker itself. Online numbers and the pass@1 of Sec. 5.2 therefore measure different things: pass@1 is the correctness rate on paired samples and is meaningful only when training configurations are compared on the same test set under the same correctness rule; online metrics are HR behavioral feedback after the ranking changes, whose counterfactual is the absence of this signal. There is no conversion between them, and the online gain cannot be attributed entirely to the classifier, since it also contains the ranking effect of the signal entering the re-ranking weights.

\textbf{The LLM should intervene in band and by job family, not at full volume.} The conclusion yields two reusable criteria: a \textbf{placement criterion} (in-band weighting only) and a \textbf{job-family boundary} (effective for soft-semantic families, harmful for hard-skill families). The offline in-band gain also explains why the online global effect is zero: the signal's return can only be realized through stratified rollout.

\subsection{Reinforcement Learning Results (RQ4: How Should the Curriculum Be Chosen?)}

\textbf{Evaluation setup.} Gaps between curricula are on the order of 1--3 pp, which the one SE ($\pm$1.5 pp) of 1,063 samples cannot resolve, so we draw expanded stratified sets: 4,388 samples for dimension extraction and 3,587 for dimension-level matching, stratified by fine-grained job family, job attribute (internship/part-time/full-time, campus/experienced), and employer type, which brings one SE down to $\pm$0.5 and $\pm$0.8 pp. Overall matching reuses the 4,093 binary stratified samples ($\pm$0.8 pp). The metric is the \textbf{exact-match rate}, the share of samples whose reward reaches the correctness threshold, the same protocol as pass@1 in Sec. 5.1; the difference is that it comes from one output per sample in a single evaluation rather than an unbiased estimate over 256 draws, so it reads as a single large-sample observation of pass@1. The four curricula share the base (E9 cold start), the hyperparameters, and the epoch budget; construction differences are in Table 8 of Sec. 4.5, gains over cold start are in Fig. 7, and full values for the four curricula and the four closed-source models are in Table 10.

\begin{table}[htbp]
\centering
\caption{RLHF: the four curricula against the teacher models (exact-match rate, \%).}
\label{tab:10}
\footnotesize
\resizebox{\ifdim\width>\linewidth\linewidth\else\width\fi}{!}{%
\begin{tabular}{lrr}
\toprule
Configuration & Dimension extraction (4,388) & Dimension-level matching (3,587) \\
\midrule
Qwen3-4B zero-shot (base) & 23.04 & 14.22 \\
SFT cold start (E9) & 72.36 & 59.77 \\
+ RL1 random & 86.62 & 62.98 \\
+ RL2 easy-to-hard & 86.12 & 61.97 \\
+ RL3 hard-to-easy & 85.37 & 62.22 \\
+ RL4 adaptive & \textbf{88.42} & \textbf{64.12} \\
Qwen3.7-Max (teacher, flagship) & 82.00 & 71.93 \\
DeepSeek-V4-Pro-0813 (teacher, flagship) & 68.16 & 67.72 \\
Qwen3.7-Plus (teacher, mid-tier) & 67.57 & 62.67 \\
DeepSeek-V4-Flash-0731 (reference, mid-tier) & 53.44 & 61.50 \\
\bottomrule
\end{tabular}
}
\par\smallskip{\footnotesize\raggedright\setlength{\parindent}{0pt} Note: All values are single no-CoT outputs under the reward and correctness thresholds of Sec. 4.4; the two columns belong to two evaluation sets (4,388 and 3,587 samples), so absolute values are not comparable across columns. Teacher rows are each teacher's standalone output, not the consensus label fused from six teachers. The closed-source references take one flagship and one mid-tier model from each of two vendors to locate the tier of our post-trained 4B model; GLM-5.1, DeepSeek-R1, and Kimi-2.6 are not included. The version numbers 0813/0731 of the DeepSeek models denote vendor updates after the labeling stage, and evaluation uses the current version inside the evaluation window (September--October 2026). The zero-shot base is evaluated on the same expanded set and is not directly comparable with the 1,063-sample set of Table A.1; outputs that cannot be parsed are counted as errors rather than discarded.\par}
\end{table}

\begin{figure}[htb]
\centering
\includegraphics[width=0.82\linewidth]{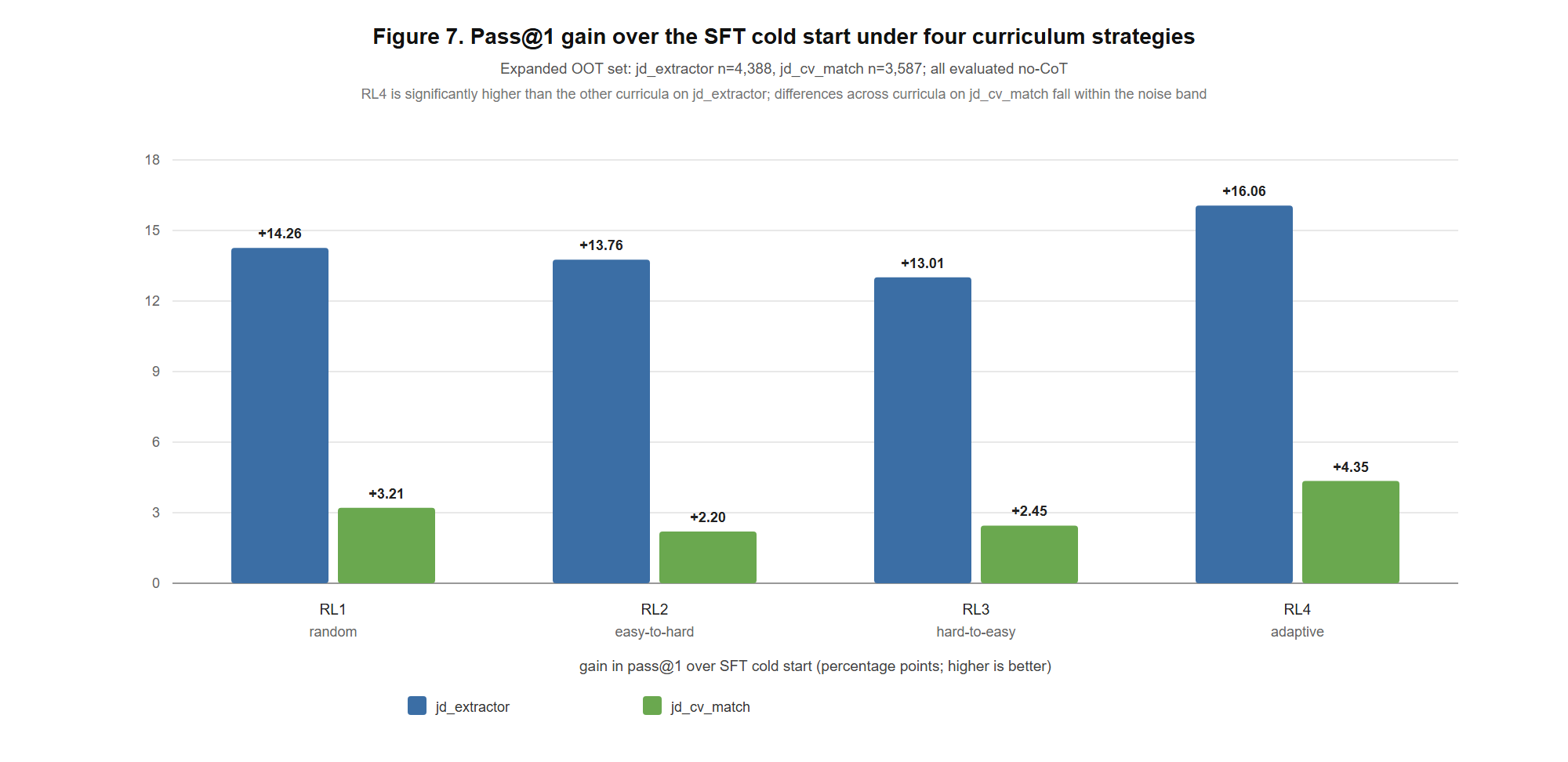}
\caption{Gain of the four curricula over cold start on dimension extraction and dimension-level matching; all four overall-matching groups fall inside the noise band and are not plotted, with their $P_1$ comparison in Fig. 8.}
\label{fig:7}
\end{figure}

\textbf{SFT carries the main gain and RL adds a second lift.} Starting from the zero-shot base, SFT lifts extraction from 23.04 to 72.36 (+49.32 pp) and dimension-level matching from 14.22 to 59.77 (+45.55 pp); on the aligned model, RL4 adds a further +16.06 pp on extraction and +4.35 pp on dimension-level matching (the latter with z$\approx$3.8, significant). The RL gain tracks task verifiability: extraction rewards can be checked field by field with almost no ambiguity, so policy gradients work best; dimension-level matching must judge whether the evidence holds dimension by dimension, the reward is sparser, and the lift is smaller.

\textbf{A fixed curriculum does not beat random; the gain comes from re-deriving the training distribution as updates proceed.} RL1--RL3 are three permutations of one multiset. On extraction, RL2 and RL3 sit at $-$0.50 and $-$1.25 pp relative to RL1, and on dimension-level matching at $-$1.01 and $-$0.76 pp; the static curriculum spread of 1.25/1.01 pp stays below the resolution of the two-proportion difference (2$\times$SE$\approx$1.41/2.28 pp), so easy-to-hard brings no discernible gain over random shuffling, in line with the multi-task observation of [23]. RL4, the only group that changes the source of the training distribution, is best on both tasks. The ordering is RL4 > RL1 > RL2 > RL3 on extraction and RL4 > RL1 > RL3 > RL2 on dimension-level matching; the relative standing of static curricula flips with the task and looks more like training-side fluctuation.

\textbf{The curriculum gap is statistically visible only on extraction, and the adaptive gain concentrates late.} On extraction, RL4's +1.80/+2.30/+3.05 pp over the three static curricula all exceed 2$\times$SE ($\approx$1.41 pp) and also exceed the measured spread of the static curricula themselves (1.25 pp); on dimension-level matching, RL4's lead of +1.14/+1.90/+2.15 pp only approaches the margin against RL2 (p$\approx$0.06) and stays within 2$\times$SE ($\approx$2.28 pp) against RL1/RL3. ``Adaptive curriculum is best'' is therefore strictly limited to extraction, and on dimension-level matching we claim only ``no worse than the other curricula''. From epoch 2 to epoch 4, RL4 gains most (+6.76/+2.25 pp), against +2.85--3.71 and $-$0.13--1.08 pp for the static curricula; at epoch 2, RL4 is actually the lowest of the four on extraction (81.66\%) and only third on dimension-level matching (61.87\%). This late reversal agrees with the assumption behind the adaptive design: the difficulty labels of $t_0$ do not reflect the model's actual ability early in training, and the later the stage, the more the re-sampling and new samples brought by refreshed labels matter. This explanation is mechanistic inference; no per-sample difficulty trajectory was analysed.

One factor cannot be decoupled in this design: the learning rate decays by cosine to 0.1 of peak (see Sec. 4.5), so curricula place samples of different difficulty into different learning-rate stages, and even order alone may interact with the optimization schedule. Compared with RL1, RL4 changes three things at once: it re-annotates difficulty each round, re-selects the interval at $\hat p\in[0.2,0.8]$ within a tier, and rotates samples each round. We therefore limit the conclusion to whether the training distribution needs rebuilding as the model updates, and do not split the relative contribution of the three; an ablation that separates them is left for future work.

\textbf{Teacher comparison: extraction overtakes, dimension-level matching still trails.} On extraction, RL4 (88.42) surpasses all four closed-source baselines, by 6.42 pp over the strongest teacher Qwen3.7-Max (82.00); the SFT cold start (72.36) is still 9.64 pp below that teacher, so RL moves the student from behind the strongest teacher to above every baseline. On dimension-level matching the strongest teacher still leads, but the gap narrows from $-$12.16 pp at SFT to $-$7.81 pp at RL4, and RL4 already exceeds Qwen3.7-Plus (+1.45) and DeepSeek-V4-Flash (+2.62), trailing only Qwen3.7-Max and DeepSeek-V4-Pro ($-$7.81 and $-$3.60). The capability ladder of Sec. 4.3 explains the distribution: extraction is source-constrained reading and copying with a fully verifiable reward, so a small model under RL can hold the format better than a large one; dimension-level semantic matching needs deeper judgment, and the 4B model retains a residual gap.

\textbf{The protocol behind overtaking the teachers.} Teacher scores are each teacher's standalone output, decoded under exactly the same conditions as the student (single no-CoT output), so the gap does not come from inference mode; nor from version recency, since teachers are scored at their current versions within the evaluation window and the student still overtakes them on extraction. The student's supervision comes from the fused labels of Sec. 4.1.2: six-teacher consensus voting plus online HR label verification, with samples below 2/3 agreement sent to manual review. Reviewed samples take 8.3\% and 15.1\% of all training samples (see Sec. 4.1.2), but the rate at which review overturns the majority vote is not recorded, so we can describe the process here but cannot conclude that majority vote plus review beats any single teacher's raw output. The 88.42 against 82.00 measures student versus the single strongest teacher, not student versus the label source, and gives no ground for inferring that a 4B model now understands semantics better than a large model. The same reasoning explains why the strongest teacher still leads on dimension-level matching: that task involves finer semantic trade-offs, teacher disagreement is higher, the share that manual review can adjudicate is lower, and fused labels gain less over a single teacher.

\textbf{Overall matching: RL neither degrades nor improves.} The exact-match rate moves from 0.6435 at cold start to 0.6387--0.6467, i.e., $-$0.48 to +0.32 pp across the four groups, all inside one SE ($\pm$0.8 pp). Behaviorally, RL pushes decisions toward no-match, and since the RL training set holds match and no-match at 1:1, the shift is not caused by a class prior: positive-feedback recall falls from 0.6313 to 0.5973--0.6246, negative-feedback recall is 0.6537--0.6972 (cold start 0.6567, only RL1 slightly lower), match precision stays at 0.6592--0.6799, and overall discrimination is essentially unchanged (Fig. 8). The reason lies in differing verifiability across the three tasks: extraction rewards can be checked dimension by dimension and dimension-level matching is per-dimension evidence judgment, whereas the overall-matching reward only reflects whether the whole sample is judged right, and the within-group advantage has no partially correct intermediate signal to work with; with HR labels noisy as well, the room for optimization is small. Corroborating evidence: on the same 4,093 samples, the four closed-source models (except Qwen3.7-Plus) together with our SFT cold start, RL3, and RL4 all fall between 0.6435 and 0.6496 in $P_1$, a span of only 0.6 pp, and the ordering by tier does not agree with $P_1$, so the dominant error term has shifted from model capacity to HR label noise.

\begin{figure}[htb]
\centering
\includegraphics[width=0.82\linewidth]{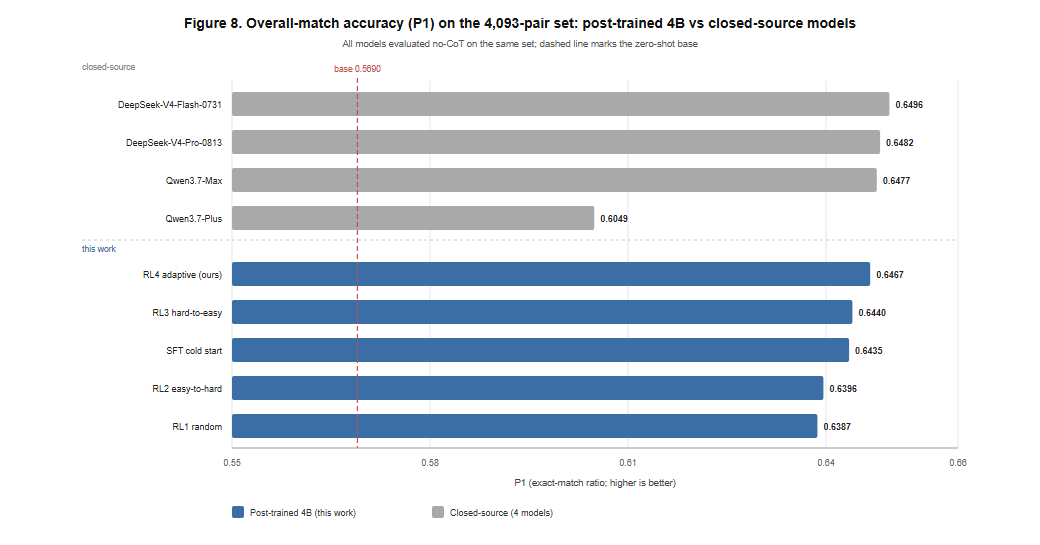}
\caption{$P_1$ comparison for overall matching: cold start, the four curricula, and four closed-source models, with the zero-shot base marked by a dashed line.}
\label{fig:8}
\end{figure}

\textbf{SFT sets the capability ceiling; the RL increment depends on reward density.} Decomposing the total gain by base $\to$ SFT cold start $\to$ RL4, SFT contributes +49.32/+45.55/+7.45 pp, or 75.4\%/91.3\%/95.9\% of the total, and RL adds +16.06/+4.35/+0.32 pp. The bulk of post-training gain comes from cold start, consistently across the three tasks; RL contributes a substantial increment only where the reward can give dense, low-noise judgments on the internal structure of the output. This matches the observation that RLVR mainly reweights within the base model's existing distribution rather than injecting new capability [25]: once the reward degrades to a single label for the whole sample, and the label itself is noisy, the within-group relative advantage cannot tell which step went wrong, the optimization signal disappears, and RL can only shift decision bias without improving discrimination.

In this study task difficulty and reward density jointly order that gradient, and the two cannot be separated. We therefore do not claim that harder tasks make RL less effective: on difficult tasks with clear rules and automatic verification, such as mathematics and code, RL has repeatedly proven effective [14, 15] and even beats SFT in out-of-distribution generalization [37]. Our boundary is narrower: on semantic judgment tasks with noisy human labels, RL's marginal return is far below that on structural extraction tasks.

\subsection{Serving Measurements and Deployment Form}

\textbf{Deployed form.} Production serves the final model: SFT cold start (E9) followed by the GSPO adaptive curriculum (RL4), mounted as a LoRA adapter on the Qwen3-4B base and deployed through vLLM [38]. Both scenarios share this version, and online inference is uniformly no-CoT. The inference cluster consists of several NVIDIA L40 GPUs, each running one full service instance without tensor or pipeline parallelism, aggregated and load-balanced by a VIP layer. The stress test targets a single GPU: 1,000 requests per task, Poisson arrivals (burstiness factor = 1.0), maximum concurrency 8 per GPU, and no fixed arrival rate, that is, a saturated load test, with end-to-end latency. Since each GPU is an independent instance with no cross-GPU splitting, whole-cluster throughput scales linearly from one GPU.

\begin{table}[htbp]
\centering
\caption{Serving stress test of the three tasks (single NVIDIA L40, maximum concurrency 8).}
\label{tab:11}
\small
\begin{tabular}{lrrrrr}
\toprule
Task & Single-GPU QPS & Mean (ms) & P50 (ms) & P90 (ms) & P99 (ms) \\
\midrule
Overall matching & 5.55 & 1,439 & 1,384 & 1,886 & 2,670 \\
Dimension extraction & 7.34 & 1,084 & 903 & 2,087 & 3,580 \\
Dimension-level matching & 1.43 & 5,582 & 5,015 & 9,597 & 14,792 \\
\bottomrule
\end{tabular}
\par\smallskip{\footnotesize\raggedright\setlength{\parindent}{0pt} Note: Single-GPU QPS is throughput under the saturated test (concurrency 8); latency is end-to-end and includes pre- and post-processing.\par}
\end{table}

\textbf{The ad-invitation window still has about 1.6$\times$ headroom.} That pipeline calls overall matching only; in the current deployment, capacity inside the ten-minute window is about 1.6 times the actual online call volume, and the headroom mainly absorbs traffic fluctuation.

\textbf{Resume screening stays inside the latency limit.} Extraction and dimension-level matching run in series, about 1.1 s plus 5.6 s, roughly 6.7 s in the mean, and about 3.6 s plus 14.8 s, roughly 18.4 s at P99, both well inside the one-minute limit. Dimension-level matching is the slowest of the three steps: it must output a reason per dimension, generating 221 tokens on average, far above the 8 of overall matching and the 46 of extraction, which also makes it the focus of further optimization.

\textbf{The cost of CoT follows directly from generation volume.} The teacher-side CoT cap is 5,000 tokens, while measured no-CoT output averages only 8 (overall matching), 46 (extraction), and 221 (dimension-level matching) tokens, a factor of 23--625. From measured latency and average generation volume, the decoding cost per token is about 20--25 ms; extrapolating linearly, decoding 5,000 tokens for one request takes about 2 minutes, and even with the whole cluster running concurrently the throughput stays far below the request rate an online scenario needs. That cannot sustain the pair volume of one ad-invitation batch, and it exceeds the one-minute limit of resume screening, which is the direct basis for enforcing no-CoT in both scenarios.

\textbf{Replacement is limited to the first two steps.} The screening pipeline consists of extraction, dimension-level matching, and a downstream decision layer. Replacement covers only the first two: they are shared across scenarios and can be aligned with one dataset and one criterion, whereas the downstream layer differs by scenario and is tightly coupled to its own decision rules, so it stays with its existing logic. With the boundary drawn, the replacement target is enumerable and can be accepted with a unified OOT set and correctness rule, without growing with the number of scenarios.

\textbf{The replacement criterion holds.} The goal is to remove the dependence on per-call external APIs, on the premise that model quality is no lower than Qwen3.7-Plus and DeepSeek-V4-Flash. Against those two references, our post-trained 4B model already exceeds both on the two structured tasks of resume screening: extraction reaches 88.42 against 67.57 for Qwen3.7-Plus (+20.85 pp) and 53.44 for DeepSeek-V4-Flash (+34.98 pp); dimension-level matching reaches 64.12 against 62.67 (+1.45 pp) and 61.50 (+2.62 pp). With a whole-pipeline mean of 6.7 s and P99 of 18.4 s, and with self-hosted deployment, the three premises of quality, latency, and deployment form hold together.

\textbf{Re-ranking takes a different path.} On the re-ranking pipeline, overall matching is level with the best of the four closed-source models tested: RL4 reaches 0.6467 and DeepSeek-V4-Flash 0.6496, a gap of 0.3 pp inside the noise band. But RL brings no discernible gain on this task (Sec. 5.5), and its increment exists only inside a re-ranking band (Sec. 5.4), so the only deployable form for this pipeline is in-band signal intervention, not whole-chain replacement. This is the fundamental reason the two scenarios end in different deployment paths.

\section{Limitations and Threats to Validity}

\textbf{Internal validity: a single training trajectory limits the precision of effect sizes.} Each of the four curricula completes one full training trajectory (4 epochs), and the comparison is controlled: RL1 to RL3 share one multiset, all four groups share hyperparameters, the epoch budget, and no-CoT decoding, and differences come only from how the training distribution is constructed. The price is that variance across repeated runs cannot be reported. We take the measured spread of the three static curricula, which share an identical sample multiset and differ only in order, as an empirical bandwidth: 1.25 pp for dimension extraction, 1.01 pp for dimension-level matching, and 0.53 pp for overall matching. This bandwidth covers data order, the main random source, but not others such as parameter initialization, so we draw conclusions only for effects beyond it: on extraction, RL4's +1.80 to +3.05 pp exceeds the bandwidth; on dimension-level matching, RL4's +1.14 to +1.90 pp against RL1 and RL3 is of the same order as the bandwidth, so for that task we claim only that it is no worse than the other curricula. The difference tests of Sec. 5.5 use a conservative independent two-proportion estimate rather than a per-sample paired McNemar test; a paired test over the same test set and the same samples has higher power and would only strengthen the existing conclusions. Two questions remain open: the abstention collapse of E5 is supported only at the class level, without tracking the prediction distribution across checkpoints and training steps, and all four curricula are compared under GSPO without a GRPO control, so the ordering applies to the sequence-level ratio setting only.

\textbf{Attribution boundary of the online evidence.} The A/B splits traffic layers at random; the treatment group scores jointly with the LLM and the original re-ranker, the control group with the original re-ranker alone, so between-group differences are attributable to introducing this signal. The experiment ran for two months with an unchanged model version, was tallied separately for August and September and then combined by difference-in-differences to control monthly fluctuation, and used same direction in both months as the filter for job-family-level conclusions; a single month's point estimate is not read as a precise effect size. The subset results after excluding the two family types form a post-hoc split without multiple-comparison correction and serve as directional evidence only (see Sec. 5.4).

\textbf{External validity: limited transferability.} The evaluation set spans January to June 2026 and covers two recruiting cycles (Q1 and Q2) but not a full year or a cross-year cycle; the data come from two application scenarios of a single company, and the language is Chinese. The conclusion that a post-trained 4B model is no worse than Qwen3.7-Plus and DeepSeek-V4-Flash on the two screening tasks therefore applies to semantic matching in Chinese recruitment and does not extend to other languages or industries. The scale control is limited in the same way: 32B covers overall matching only, its step budget matches 4B, and the high-k range of pass@k is compared in shape only, without cross-scale significance inference. The three evaluation sets serve different purposes: 1,063 samples for the main ablation and the budget control, the expanded sets (4,388 for extraction, 3,587 for dimension-level matching) for the curriculum comparison, and 4,093 for the classification metrics of overall matching. Their sizes differ, so comparison runs vertically within one table and never across tables by absolute value.

\textbf{Construct validity: a gap remains between metrics and operational goals.} To keep the three tasks comparable, dimension-level matching is evaluated on a single validated-correct extraction output, whereas online the two are cascaded and end-to-end quality also depends on upstream extraction errors. We do not estimate how that error propagates and leave it as an online monitoring item.

\textbf{Measurement noise: HR labels cannot be eliminated.} The ground truth of overall matching rests on online HR feedback and contains some mislabels. Multi-teacher voting and coverage filtering clean them up (see Sec. 4.1.2) but cannot remove them. Sec. 5.5 offers an indirect sign: on overall matching, apart from Qwen3.7-Plus, the other three closed-source models differ from one another by less than 0.2 pp in $P_1$ and sit together with our SFT, RL3, and RL4 between 0.6435 and 0.6496, with no correspondence to tier, which indicates that at this magnitude the metric can no longer separate model capability.

\section{Conclusion}

Resume screening must return within one minute and ad-invitation ranking must consume a whole batch within ten minutes, so long CoT is excluded and the feasible region narrows to a 4B-class single model with no-CoT inference. Inside that boundary, we organize three tasks into a capability ladder, with inputs from one source and training samples drawn independently per task so that they never overlap; we produce their data through one distillation and annotation pipeline, complete an SFT cold start followed by GSPO-based RL, and validate the result on offline evaluation and two online scenarios.

At cold start the choices differ widely in magnitude. Inference mode has to match deployment: no-CoT is consistently better on extraction and dimension-level matching, by about 10 pp of pass@1 on extraction; on overall matching, CoT training data adds only 1.3--1.6 pp without significance, while CoT inference costs one to two orders of magnitude more decoding (see Sec. 5.6), so neither route pays off. Label space matters more: the undecided possible-match class costs about 8 pp on overall matching, not because of the 3-class training form but because it dilutes the main-class discrimination signal. Budget and scale are not bottlenecks: after halving the budget the no-CoT groups lose single-shot hits while coverage rises, which is distribution dispersion rather than lost capability, and 32B brings no consistent gain at equal data and steps, with its best pass@1 on par with 4B. Taken together, the recommended configuration is E9, which assigns inference mode per task and also serves as the RL starting point.

RL works only where the reward can verify the internal structure of the output item by item. Across the four controlled groups, RL4 posts the highest numbers on both structured tasks: extraction rises from 72.36 at cold start to 88.42, 1.80 to 3.05 pp above the three static curricula; the lead on dimension-level matching stays inside the detection resolution, so we claim only that it is no worse than the others. Neither easy-to-hard nor hard-to-easy shows a discernible gain over random sampling, which says that changing the source of the training distribution is more effective than reordering it. On overall matching, RL matches cold start while shifting decisions toward no-match, with discrimination unchanged.

Breaking the two stages apart, SFT accounts for 75\% to 96\% of the total gain on the three tasks, and the RL increment falls with reward verifiability: 16.06 pp on extraction, 4.35 pp on dimension-level matching, and inside the noise band on overall matching. When the reward locates errors item by item and the criterion is deterministic, the within-group advantage lands on specific fields and the increment can reach double digits; dimension-level matching splits the judgment into per-dimension classification, denser than overall matching, but each dimension is already an atomic classification whose decision depends on semantic similarity and noisy labels, so the increment drops to single digits; once the reward degrades to one label per sample, the within-group advantage has no way to locate the error and can only shift decision bias. On domain semantic tasks with noisy human labels, the right order is to get the data quality, label space, and inference mode of SFT right first, and to treat RL as conditional refinement rather than a default second stage.

The two scenarios therefore end in different deployment forms. On the two structured tasks of resume screening, dimension extraction is no worse than Qwen3.7-Max and DeepSeek-V4-Pro, dimension-level matching trails the two by 3.6 to 7.8 pp, and neither task falls below Qwen3.7-Plus or DeepSeek-V4-Flash; with a whole-pipeline mean of 6.7 s and P99 of 18.4 s under self-hosted deployment, whole-chain replacement is within reach. The ad-invitation increment exists only inside a pCVR band and splits by job family, with soft-semantic families gaining and hard-skill families losing, so this signal can only be opened in band and differentiated by job family. The former permits whole-chain replacement and the latter only local intervention, and the difference turns on whether the task itself can be measured by an offline criterion.

This conclusion applies to domain semantic tasks whose labels are noisy, whose outputs are structured, and whose rewards cannot be fully verified. On difficult tasks with clear rules and automatic verification, the return of RL has been shown repeatedly, and even beats SFT in out-of-distribution generalization. Cross-language and cross-industry transferability, and the propagation of end-to-end cascading errors, are not covered here and are left for future work.

\appendix
\makeatletter\@addtoreset{table}{section}\makeatother
\renewcommand{\thesection}{Appendix~\Alph{section}}
\renewcommand{\thesubsection}{\Alph{section}.\arabic{subsection}}
\renewcommand{\thetable}{\Alph{section}.\arabic{table}}
\setcounter{table}{0}

\section{Full pass@k for the Main Ablation and the Halved Budget}

Table A.1 reports pass@k for the main-ablation groups, including the untuned baseline. All evaluation uses no-CoT inference on 1,063 OOT samples per task; the overall-matching baseline follows the binary setting and is not directly comparable with the 3-class groups E1 and E2.

\begin{table}[htbp]
\centering
\caption{Main-ablation pass@k (1,063 samples, \%).}
\label{tab:A1}
\footnotesize
\resizebox{\ifdim\width>\linewidth\linewidth\else\width\fi}{!}{%
\begin{tabular}{llrrrrr}
\toprule
Task & Group & pass@1 & pass@16 & pass@64 & pass@128 & pass@256 \\
\midrule
\multirow{6}{*}{Dimension extraction} & BASE (zero-shot) & 24.08 & 31.53 & 34.89 & 35.95 & 37.10 \\
 & E1 (3-class + CoT) & 58.33 & 87.49 & 91.91 & 93.13 & 93.79 \\
 & E2 (3-class + no-CoT) & 68.20 & 92.29 & 95.11 & 95.48 & 95.86 \\
 & E3 (binary + CoT) & 58.98 & 86.92 & 92.10 & 93.60 & 94.07 \\
 & E4 (binary + no-CoT) & 69.33 & 92.19 & 95.30 & 95.48 & 95.67 \\
 & E9 (mixed) & 70.74 & 91.53 & 93.98 & 94.64 & 95.20 \\
\multirow{6}{*}{Dimension-level matching} & BASE (zero-shot) & 14.33 & 19.67 & 21.50 & 22.33 & 23.50 \\
 & E1 & 57.38 & 78.74 & 85.32 & 86.45 & 87.49 \\
 & E2 & 59.83 & 82.31 & 89.28 & 91.44 & 92.10 \\
 & E3 & 57.10 & 78.27 & 85.51 & 86.64 & 87.58 \\
 & E4 & 59.27 & 83.35 & 89.28 & 90.97 & 91.91 \\
 & E9 & 60.02 & 83.07 & 88.15 & 89.93 & 91.06 \\
\multirow{6}{*}{Overall matching} & BASE (zero-shot, binary) & 57.07 & 58.45 & 58.55 & 58.66 & 58.77 \\
 & E1 & 55.69 & 74.13 & 76.58 & 76.76 & 76.86 \\
 & E2 & 54.09 & 75.63 & 77.61 & 77.99 & 78.08 \\
 & E3 & 63.78 & 77.23 & 79.12 & 79.12 & 79.21 \\
 & E4 & 62.46 & 79.30 & 81.37 & 81.66 & 81.75 \\
 & E9 & 63.22 & 77.99 & 80.06 & 80.15 & 80.34 \\
\bottomrule
\end{tabular}
}
\par\smallskip{\footnotesize\raggedright\setlength{\parindent}{0pt} Note: BASE is the untuned original Qwen3-4B with the same main template, sampling parameters, and inference mode as the fine-tuned groups, n=256. The BASE row for overall matching uses a different label space from E1 and E2, so its pass@1 is not directly comparable.\par}
\end{table}

The halved groups cut samples and steps together (40k/1250 $\to$ 20k/625), with epoch count and the shape of the learning-rate schedule unchanged and warmup reduced from 40 to 20 steps (see Sec. 4.2), so they measure the training budget itself rather than data volume alone. Tables A.2 to A.4 report pass@k for the three tasks, and Table A.5 the classification metrics of overall matching.

\begin{table}[H]
\centering
\caption{Halved groups, overall matching pass@k (1,063 samples, \%).}
\label{tab:A2}
\small
\begin{tabular}{lrrrrr}
\toprule
Configuration & pass@1 & pass@16 & pass@64 & pass@128 & pass@256 \\
\midrule
E5 (3-class + CoT) & 25.68 & 36.12 & 38.57 & 38.85 & 39.79 \\
E6 (3-class + no-CoT) & 49.76 & 80.71 & 83.44 & 83.82 & 84.29 \\
E7 (binary + CoT) & \textbf{62.65} & 72.34 & 74.88 & 74.98 & 75.07 \\
E8 (binary + no-CoT) & 60.11 & \textbf{87.30} & \textbf{89.65} & \textbf{89.65} & \textbf{89.75} \\
\bottomrule
\end{tabular}
\par\smallskip{\footnotesize\raggedright\setlength{\parindent}{0pt} Note: Bold marks the highest value in the corresponding column.\par}
\end{table}

\begin{table}[H]
\centering
\caption{Halved groups, dimension-level matching pass@k (1,063 samples, \%).}
\label{tab:A3}
\small
\begin{tabular}{lrrrrr}
\toprule
Configuration & pass@1 & pass@16 & pass@64 & pass@128 & pass@256 \\
\midrule
E5 & 37.82 & 55.97 & 59.92 & 60.77 & 61.99 \\
E6 & \textbf{53.15} & \textbf{81.94} & \textbf{89.65} & \textbf{91.44} & \textbf{92.76} \\
E7 & 38.66 & 55.13 & 60.11 & 62.09 & 63.22 \\
E8 & 52.21 & 79.30 & 88.15 & 89.09 & 90.03 \\
\bottomrule
\end{tabular}
\par\smallskip{\footnotesize\raggedright\setlength{\parindent}{0pt} Note: Bold marks the highest value in the corresponding column.\par}
\end{table}

\begin{table}[H]
\centering
\caption{Halved groups, dimension extraction pass@k (1,063 samples, \%).}
\label{tab:A4}
\small
\begin{tabular}{lrrrrr}
\toprule
Configuration & pass@1 & pass@16 & pass@64 & pass@128 & pass@256 \\
\midrule
E5 & 31.89 & 60.68 & 67.64 & 70.18 & 71.97 \\
E6 & 59.55 & 89.09 & 93.23 & 94.26 & 95.30 \\
E7 & 32.27 & 62.65 & 69.61 & 71.50 & 73.38 \\
E8 & \textbf{60.02} & \textbf{90.40} & \textbf{94.26} & \textbf{95.30} & \textbf{95.86} \\
\bottomrule
\end{tabular}
\par\smallskip{\footnotesize\raggedright\setlength{\parindent}{0pt} Note: Bold marks the highest value in the corresponding column. The CoT configuration E7 does not collapse on overall matching, but degrades visibly on dimension extraction and dimension-level matching; E5 is the exception, explained below.\par}
\end{table}

\textbf{The damage from halving CoT concentrates on structured-output tasks.} After halving, dimension extraction and dimension-level matching drop by about 26 pp and about 19 pp, and pass@256 is 20 to 25 pp lower as well; overall matching loses only 1.13 pp (E7), with E5 the sole exception. This split cannot be explained by chain length: teacher chains for overall matching and extraction are of similar length, yet the degradation differs by about 25 pp. The difference therefore lies in the output space: the first two tasks generate a multi-field structured sequence, and once the chain is diluted a local field fails outright with no shared base to fall back on; overall matching emits one label and can still recover it from global semantics.

\textbf{E5 collapses because of the undecided class.} It reaches pass@1 of only 25.68\% on overall matching, and 2,543 of its 4,093 predictions (62.1\%) are judged possible match. Under the same halving, switching only the label space to binary gives E7 62.65\%; keeping the undecided class but switching to no-CoT gives E6 49.76\%. Possible match is by construction the disputed samples where teacher and HR labels conflict (see Sec. 4.1.2), so its boundary is blurred to begin with; halving reduces these samples further, chain supervision is the easiest to pull off course by noise, and the model pushes a large batch of samples into this buffer class that carries no online weight.

\textbf{No-CoT configurations lose little after halving.} E6 and E8 sit 2.3 to 9.3 pp below the full groups at pass@1, but at k$\ge$16 they fall only 0.4 to 4.1 pp on dimension extraction and dimension-level matching and run 5.1 to 8.3 pp higher on overall matching. The capability boundary is still there; what changes is where a single sample lands (see Sec. 5.3).

\textbf{The halved groups are not better.} pass@1 is uniformly lower (E8 60.11 against E4 62.46 and E6 49.76 against E2 54.09 on overall matching), so data volume remains a first-order positive factor; the k$\ge$16 overtaking on overall matching reflects the shape of the output distribution only (see Sec. 5.3) and cannot be read as halving doing better.

\begin{table}[H]
\centering
\caption{Halved groups, overall-matching classification metrics (4,093 samples, pass@1).}
\label{tab:A5}
\small
\resizebox{\ifdim\width>\linewidth\linewidth\else\width\fi}{!}{%
\begin{tabular}{llrrrr}
\toprule
Configuration & Class & P & R & F1 & Predicted possible match \\
\midrule
\multirow{2}{*}{E5 (3-class + CoT)} & no-match & 0.7965 & 0.0911 & 0.1636 & 2,543 (62.1\%) \\
 & match & 0.6790 & 0.4245 & 0.5224 &  \\
\multirow{2}{*}{E6 (3-class + no-CoT)} & no-match & 0.6072 & 0.5722 & 0.5892 & 620 (15.1\%) \\
 & match & 0.6514 & 0.4958 & 0.5630 &  \\
\multirow{2}{*}{E7 (binary + CoT)} & no-match & 0.6168 & 0.5600 & 0.5870 & --- \\
 & match & 0.6222 & 0.6756 & 0.6478 &  \\
\multirow{2}{*}{E8 (binary + no-CoT)} & no-match & 0.6789 & 0.4208 & 0.5195 & --- \\
 & match & 0.6013 & 0.8144 & 0.6918 &  \\
\bottomrule
\end{tabular}
}
\par\smallskip{\footnotesize\raggedright\setlength{\parindent}{0pt} Note: P is precision and R recall. This table belongs to a different evaluation set from Tables A.1 to A.4, so values cannot be compared item by item; it shares the evaluation set of Table 9. $P_1$ (overall exact-match rate) is 0.2636 for E5, 0.5326 for E6, 0.6198 for E7, and 0.6245 for E8, against 0.5781, 0.5649, 0.6423, and 0.6321 for the full groups E1 to E4. $P_2$ (the correctness rate after removing possible match) reaches 0.6961 on E5, but its denominator holds only 1,550 samples (37.9\%), a selection bias caused by abstention that cannot be read as stronger discrimination, which is why we treat $P_2$ as a diagnostic only.\par}
\end{table}

Paired comparisons within the same set locate the source of the differences. E8 and E4 are both binary and no-CoT and differ only in budget: after halving, E8's match recall is 14.4 pp higher and its precision 3.6 pp lower than E4, while overall accuracy is only 0.76 pp lower. The change shows up mainly as a shift of the decision tendency toward match rather than a large drop in accuracy. E6 and E8 are both halved and no-CoT and differ only in class space: E6 keeps the undecided class and E8 has two classes, and removing the third lifts match recall from 0.4958 to 0.8144 and F1 from 0.5630 to 0.6918. The undecided class does not buffer misjudgments; it absorbs a considerable share of samples that could have been judged match.

\section{32B Scale Comparison (Overall Matching Only, 1,063 Samples, \%)}

The 32B groups use the same data, the same training steps, and the same learning-rate schedule as the corresponding 4B groups (warmup about 3\% of the steps): E3-32B and E4-32B reuse the full data of E3 and E4, while E7-32B and E8-32B reuse the halved data of E7 and E8. Only the parameter count differs between the two scales, so this is a scale comparison at equal data and steps.

\begin{table}[H]
\centering
\caption{Overall-matching pass@k (1,063 samples, \%).}
\label{tab:B1}
\small
\resizebox{\ifdim\width>\linewidth\linewidth\else\width\fi}{!}{%
\begin{tabular}{llrrrrr}
\toprule
Configuration & Scale & pass@1 & pass@16 & pass@64 & pass@128 & pass@256 \\
\midrule
E3 (binary + CoT, full) & 4B & 63.78 & 77.23 & 79.12 & 79.12 & 79.21 \\
E3-32B & 32B & 63.59 & 77.23 & 78.27 & 78.55 & 78.65 \\
E4 (binary + no-CoT, full) & 4B & 62.46 & 79.30 & 81.37 & 81.66 & 81.75 \\
E4-32B & 32B & 63.03 & 75.26 & 76.58 & 76.86 & 77.05 \\
E7 (binary + CoT, halved) & 4B & 62.65 & 72.34 & 74.88 & 74.98 & 75.07 \\
E7-32B & 32B & 61.62 & 77.70 & 79.12 & 79.21 & 79.21 \\
E8 (binary + no-CoT, halved) & 4B & 60.11 & 87.30 & 89.65 & 89.65 & 89.75 \\
E8-32B & 32B & 62.65 & 78.83 & 81.00 & 81.19 & 81.28 \\
\bottomrule
\end{tabular}
}
\end{table}

\begin{table}[H]
\centering
\caption{Overall-matching classification metrics (4,093 samples, pass@1).}
\label{tab:B2}
\small
\resizebox{\ifdim\width>\linewidth\linewidth\else\width\fi}{!}{%
\begin{tabular}{lrll}
\toprule
Configuration & $P_1$ & no-match P / R / F1 & match P / R / F1 \\
\midrule
E3-32B & \textbf{0.6470} & 0.6340 / 0.6349 / 0.6344 & 0.6591 / 0.6582 / 0.6586 \\
E4-32B & 0.6413 & 0.6211 / 0.6582 / 0.6391 & 0.6625 / 0.6256 / 0.6435 \\
E7-32B & 0.6411 & 0.6118 / 0.7008 / 0.6533 & 0.6772 / 0.5855 / 0.6280 \\
E8-32B & 0.6372 & 0.6225 / 0.6304 / 0.6264 & 0.6512 / 0.6435 / 0.6474 \\
\bottomrule
\end{tabular}
}
\par\smallskip{\footnotesize\raggedright\setlength{\parindent}{0pt} Note: P is precision and R recall; bold marks the highest $P_1$.\par}
\end{table}

\textbf{Scale brings no consistent gain.} The pass@1 difference of the four 32B groups against their 4B counterparts ranges from $-$1.03 to +2.54 pp (mean +0.47), with the sign flipping across groups, and no per-sample paired test is significant ($p\ge0.146$, Table C.2); on the 4,093-sample $P_1$ the difference is +0.47 to +2.13 pp, consistently but slightly higher across all four (mean +1.20), yet even the upper bound stays below two pp, out of proportion to an eightfold parameter increase. The best 32B pass@1 is E3-32B at 63.59\%, only $-$0.19 pp from E3 at 4B (63.78\%). Under this task and this data budget, enlarging the model is not an effective way to improve.

\textbf{After scale-up, CoT is still not worth it.} At 32B the pass@1 gap between CoT and no-CoT is +0.56 pp in the full groups (E3-32B against E4-32B) and $-$1.03 pp in the halved groups (E7-32B against E8-32B); at 4B the corresponding gaps are +1.32 and +2.54 pp (see Sec. 5.2 and Appendix A). The four differences point in different directions and, apart from +2.54 in the 4B halved group, all fall inside one SE; even +2.54 forms no cross-scale direction, so CoT training produces no measurable gain or degradation at either scale.

The halved groups at 32B also show higher values at high k, but with a smaller margin than at 4B. E7-32B runs 0.5 to 0.9 pp above E3-32B at k$\ge$16, and E8-32B runs 3.6 to 4.4 pp above E4-32B, against 8.0 to 8.3 pp for E8 over E4 at 4B. The direction agrees and the margin narrows with capacity, consistent with the reading of this pattern as a difference in output distribution in Sec. 5.3. This control covers overall matching only and uses the same step budget as 4B, so the main text cites only the pass@1 and $P_1$ conclusions and makes no cross-scale ordering at high k.

\section{Confusion Matrices and Supplementary Material}

\subsection{Full Confusion Matrices for Overall Matching}

Table C.1 gives the per-class prediction distribution of the four SFT configurations and E9 on the 4,093 stratified samples, with rows as ground truth and columns as prediction. There are 1,975 negative-feedback and 2,118 positive-feedback samples.

\begin{table}[H]
\centering
\caption{Overall-matching confusion matrices (4,093 samples, pass@1).}
\label{tab:C1}
\small
\resizebox{\ifdim\width>\linewidth\linewidth\else\width\fi}{!}{%
\begin{tabular}{lllr}
\toprule
Configuration & Negative feedback $\to$ no-match / possible match / match & Positive feedback $\to$ no-match / possible match / match & $P_1$ \\
\midrule
E1 (3-class + CoT) & 1,120 / 256 / 599 & 606 / 266 / 1,246 & 0.5781 \\
E2 (3-class + no-CoT) & 1,184 / 192 / 599 & 748 / 242 / 1,128 & 0.5649 \\
E3 (binary + CoT) & 1,225 / --- / 750 & 714 / --- / 1,404 & 0.6423 \\
E4 (binary + no-CoT) & 1,166 / --- / 809 & 697 / --- / 1,421 & 0.6321 \\
E9 (mixed) & 1,297 / --- / 678 & 781 / --- / 1,337 & 0.6435 \\
\bottomrule
\end{tabular}
}
\par\smallskip{\footnotesize\raggedright\setlength{\parindent}{0pt} Note: Binary groups never predict possible match, marked ``---''. $P_1$ agrees with Table 9.\par}
\end{table}

\subsection{Paired Significance Tests}

Table C.2 reports two-sided exact McNemar tests on per-sample pass@1 pairs over the 1,063 OOT samples. ``Former wins'' counts pairs where the former is judged correct and the latter wrong, and vice versa; pairs on which the two agree do not enter the test.

\begin{table}[H]
\centering
\caption{McNemar paired tests (1,063 OOT samples, pass@1).}
\label{tab:C2}
\footnotesize
\begin{tabular}{lrr}
\toprule
Pair & Former / latter wins & p \\
\midrule
E1 vs E2 & 94 / 79 & 0.287 \\
E3 vs E4 & 92 / 80 & 0.402 \\
E3 vs E1 & 119 / 43 & <0.001 \\
E4 vs E2 & 137 / 58 & <0.001 \\
E9 vs E4 & 85 / 78 & 0.639 \\
E9 vs E3 & 65 / 70 & 0.731 \\
E9 vs E2 & 126 / 40 & <0.001 \\
E5 vs E1 & 9 / 291 & <0.001 \\
E6 vs E2 & 82 / 123 & 0.005 \\
E7 vs E3 & 54 / 64 & 0.407 \\
E8 vs E4 & 85 / 106 & 0.148 \\
E5 vs E3 & 0 / 358 & <0.001 \\
E6 vs E4 & 52 / 172 & <0.001 \\
E3-32B vs E3 & 76 / 77 & 1.000 \\
E4-32B vs E4 & 98 / 92 & 0.717 \\
E7-32B vs E7 & 117 / 127 & 0.565 \\
E8-32B vs E8 & 126 / 103 & 0.146 \\
\bottomrule
\end{tabular}
\end{table}

\subsection{Teacher Versions and Labeling Call Windows}

All six teachers label in CoT mode with temperature=0.3, top\_p=0.9, and a 5,000-token CoT cap; each task uses 3 to 4 paraphrased templates, and consensus follows the fusion rules of Sec. 4.1.2. Table C.3 lists the versions and call windows of the training-data labeling stage.

\begin{table}[H]
\centering
\caption{Teacher version snapshot and labeling call windows.}
\label{tab:C3}
\small
\begin{tabular}{lll}
\toprule
Teacher & Version / release & Call window \\
\midrule
Qwen3.7-Max & released late 2026-05 & 2026-06 to 07 \\
Qwen3.7-Plus & released late 2026-05 & 2026-06 to 07 \\
GLM-5.1 & released late 2026-04 & 2026-06 to 07 \\
DeepSeek-V4-Pro & initial 2026-04 version & 2026-06 to 07 \\
DeepSeek-R1 & existing official version & 2026-06 to 07 \\
Kimi-2.6 & released 2026-04 & 2026-06 to 07 \\
\bottomrule
\end{tabular}
\par\smallskip{\footnotesize\raggedright\setlength{\parindent}{0pt} Note: These windows cover training-data labeling and apply to 2025 training samples only; test labels (January--June 2026) all come from real online HR behavior and share nothing with teacher annotation. The closed-source comparison of Fig. 8 and Table 10 was evaluated in September--October 2026, which is why the DeepSeek models use the updated 0813/0731 versions.\par}
\end{table}

Raw distillation volume is 20k for dimension extraction, 25k for dimension-level matching, and 40k for each label space of overall matching; after consistency filtering and balancing, 10k, 15k, and 15k per label space remain, corresponding to retention of about 50\%, 60\%, and 37.5\% (see Table 3).

\subsection{Prompt Samples}

We give one prompt excerpt per task. The CoT and no-CoT versions share the same backbone, and for the Qwen3 family only a trailing \texttt{/think} or \texttt{/no\_think} is appended to switch inference mode; paraphrased templates change wording style only, leaving the task definition, evaluation dimensions (8 for extraction, 9 for overall matching), criteria, output schema, and input fields equivalent. De-identification rules are in Sec. 4.1.4. Only the 3-class version of overall matching is shown: the binary version shares its 9 evaluation dimensions, input fields, and output format, and changes only the verdict criterion from three levels to two (match / no-match). The production templates are written in Chinese; the excerpts below are English translations.

\begin{tcolorbox}[breakable,colback=gray!6,colframe=gray!45,boxrule=0.4pt,arc=2pt,left=4pt,right=4pt,top=3pt,bottom=3pt]
\ttfamily\small
[Overall matching (3-class)] \\
\# Task \\
You are a senior recruitment expert and HR assessment consultant. Your core task is to assess, \\
objectively and in depth, how well a candidate fits a job from the employer's information (JD) \\
and the applicant's resume (CV), and to output the final verdict. \\
\# Evaluation dimensions (9) \\
1 Educational background  2 Enrollment type  3 Major  4 Language  5 Identity \\
6 Certificate  7 Work experience  8 Skill  9 Other special requirements \\
\# Verdict criteria (three levels) \\
match / possible match / no-match: define each level and its features (whether hard thresholds \\
are met, whether the core concerns of the job family are touched) \\
\# Output example \\
\{"verdict": "match"\} \\
\# Input \\
Current time: \{\{ meta.match\_date \}\} \\
Employer information: \{\{ jd\_prompt \}\} \\
Applicant resume: \{\{ cv\_prompt \}\} \\
/think                    \textless{}- CoT group; the no-CoT group uses /no\_think here
\end{tcolorbox}

\begin{tcolorbox}[breakable,colback=gray!6,colframe=gray!45,boxrule=0.4pt,arc=2pt,left=4pt,right=4pt,top=3pt,bottom=3pt]
\ttfamily\small
[Dimension extraction] \\
\# Role \\
You are a senior recruitment expert, skilled at extracting hiring-requirement details from a JD \\
into highly structured JSON and at ignoring job duties entirely. \\
\# Extraction rules (8 dimensions) \\
School type / Major / Language / Enrollment type / Identity / Certificate / \\
Work experience / Skill (each with a type constraint such as String or Array of Strings; \\
extracted content must stay close to the source text; empty dimensions are omitted) \\
\# Output format and example \\
\{"school\_type": ..., "major": ..., ..., "skill": ...\} \\
\# Input \\
Job title: \{\{ jd\_name \}\} \\
Job information: \{\{ jd\_desc \}\} \\
Perform the extraction and output plain JSON directly: \\
/think                    \textless{}- CoT group; the no-CoT group uses /no\_think here
\end{tcolorbox}

\begin{tcolorbox}[breakable,colback=gray!6,colframe=gray!45,boxrule=0.4pt,arc=2pt,left=4pt,right=4pt,top=3pt,bottom=3pt]
\ttfamily\small
[Dimension-level matching] \\
\# Role \\
You are a senior recruitment expert responsible for core screening work, skilled at judging \\
job-person fit by analysing job requirements (JD) and resume information (CV) in depth. \\
\# Strict field rules \\
matchPoint (the matched dimension, one of the 8 dimensions above or a sub-item) / matchRes ("match" or "no-match") \\
jdDetail (verbatim requirement from the JD) / matchDetail (matching detail) \\
\# Output format and example \\
\{"matchItems": [\{"matchPoint": "school type", "matchRes": "match", \\
\hspace*{8.5em}"matchDetail": ..., "jdDetail": ...\}, ...]\} \\
\# Input \\
Current time: \{\{ now\_time\_str \}\}  Job title: \{\{ jd\_name \}\}  Job requirements: \{\{ jd\_request \}\} \\
JD text and supplementary reference: \{\{ jd\_desc \}\}  Resume: \{\{ cv\_info \}\} \\
/think                    \textless{}- CoT group; the no-CoT group uses /no\_think here
\end{tcolorbox}

\phantomsection
\addcontentsline{toc}{section}{Statements}
\section*{Statements}

\textbf{Generative AI use.} Generative AI tools were used in preparing this paper to assist with language polishing and with the formatting of figures, tables, and references. Study design, data construction, model training, experiments, and statistical analysis were carried out by the authors; all numbers and conclusions were checked against the original results, and the authors take responsibility for the entire content.

\textbf{Competing interests.} The authors are employed by 51job, Inc., and the research data come from the company's resume screening and ad-invitation scenarios. This paper reports internal engineering practice, involves no commercial promotion, and the authors declare no other competing interests.

\textbf{Ethics and compliance.} Use of candidate data passed the company's internal compliance review; the study involves only de-identified text and aggregated behavioral metrics and presents no individual record.

\textbf{Data availability.} Bound by candidate privacy and commercial confidentiality, the JD, resume, and HR feedback data, as well as the de-identified evaluation samples and prompt templates, are not publicly released. The main text gives the data construction pipeline, the correctness rule, and the training hyperparameters, so reproduction is limited to the method and excludes the data.

\phantomsection
\addcontentsline{toc}{section}{References}
\renewcommand{\refname}{References}

\end{document}